\pdfoutput=1
\newif\ifarxiv \arxivtrue

\documentclass[11pt,journal,onecolumn]{IEEEtran}
\usepackage{amsmath,amssymb,mathtools,bm,mathrsfs}

\usepackage{amsthm}
\usepackage{cite}
\usepackage{booktabs}
\usepackage{enumitem}
\usepackage{url}
\usepackage{graphicx}
\usepackage{algorithm}
\usepackage{algpseudocode}
\ifarxiv\else\usepackage{xr-hyper}\fi
\usepackage[hidelinks]{hyperref}

\theoremstyle{plain}
\newtheorem{theorem}{Theorem}
\newtheorem{lemma}{Lemma}
\newtheorem{proposition}{Proposition}
\newtheorem{corollary}{Corollary}
\theoremstyle{definition}
\newtheorem{definition}{Definition}
\newtheorem{problem}{Problem}
\newtheorem{remark}{Remark}

\DeclareMathOperator{\diag}{diag}
\DeclareMathOperator{\TV}{TV}
\DeclareMathOperator{\dist}{dist}
\DeclareMathOperator*{\argmin}{arg\,min}
\DeclareMathOperator{\diam}{diam}
\DeclareMathOperator{\ecc}{ecc}
\DeclareMathOperator{\sub}{sub}
\DeclareMathOperator{\sinc}{sinc}
\DeclareMathOperator{\Bin}{Bin}
\newcommand{\C}{\mathbb C}
\newcommand{\one}{\mathbf 1}
\newcommand{\Ecal}{\mathcal E}
\newcommand{\Gcal}{\mathcal G}
\newcommand{\Vcal}{\mathcal V}
\newcommand{\Bcal}{\mathcal B}
\newcommand{\Ical}{\mathcal I}
\newcommand{\Scal}{\mathcal S}
\newcommand{\Ocal}{\mathcal O}
\newcommand{\Tcal}{\mathcal T}
\newcommand{\Real}{\operatorname{Re}}
\newcommand{\Ephys}{\Ecal_{\mathrm{phys}}}
\newcommand{\Gphys}{\Gcal_{\mathrm{phys}}}
\newcommand{\Fspec}{\mathfrak F_{\mathrm{spec}}}
\newcommand{\Fcom}{\mathfrak F_{\mathrm{com}}}
\newcommand{\SPT}{\Phi_{\mathrm{SPT}}}
\newcommand{\Bspec}{\Bcal^\star_{\mathrm{spec}}}
\newcommand{\Bcom}{\Bcal^\star_{\mathrm{com}}}
\newcommand{\Ksettle}{K_{\mathrm{settle}}}
\newcommand{\up}{\uparrow}
\newcommand{\dn}{\downarrow}

\newcommand{\step}[1]{\textit{#1}\enspace}
\newcommand{\tabnote}[1]{\par\vspace{4pt}\parbox{.92\linewidth}{\footnotesize #1}}
\algrenewcommand\algorithmicrequire{\textbf{Input:}}
\algrenewcommand\algorithmicensure{\textbf{Output:}}

\ifarxiv
  \newcommand{\insupp}{}
  \newcommand{\suppsec}[1]{Appendix~\ref{#1}}
\else
  \newcommand{\insupp}{ in the Supplementary Material}
  \newcommand{\suppsec}[1]{Section~\ref{#1} of the Supplementary Material}
  \newcommand{\labelsfrom}[1]{\IfFileExists{#1.aux}{\externaldocument{#1}}{\externaldocument{labels_#1}}}
\fi

\newcommand{\papertitle}{Coefficient-Specific Communication Trees for Consensus ADMM in Decentralized Imaging}

\makeatletter
\if@twocolumn\else
\renewenvironment{abstract}{\par\medskip\small\bfseries\boldmath\hspace*{1em}\textit{Abstract}---\ignorespaces}{\par\smallskip}
\renewenvironment{IEEEkeywords}{\par\small\bfseries\hspace*{1em}\textit{Index Terms}---\ignorespaces}{\par\medskip}
\fi
\makeatother

\author{Priyanka~Sinha and Eric~de~Sturler%
\thanks{P. Sinha is with the Department of Mathematics and Statistics, University of Maryland, Baltimore County, Baltimore, MD, USA (e-mail: psinha1@umbc.edu).}%
\thanks{E. de Sturler is with the Department of Mathematics, Virginia Tech, Blacksburg, VA, USA (e-mail: sturler@vt.edu).}}

\begin{document}
\title{\papertitle}
\markboth{}{Sinha and de Sturler: Coefficient-Specific Communication Trees for Consensus ADMM}
\maketitle
\begin{abstract}
Distributed imaging systems, such as networked radar arrays, reconstruct a common scene from complementary measurements acquired by spatially separated sensors. When the measurements must remain local, consensus ADMM reconstructs the image through iterative exchanges of estimates between neighboring sensors. Existing approaches often reduce the communication by optimizing the ADMM penalties over a prescribed graph. However, different sensors measure different image components, and a common graph can force the estimates of these components along unnecessarily long paths. In this paper, we design the communication graph and the penalties jointly and assign a separate spanning tree to each image component, which does not increase the communication per iteration relative to a shared tree. For separable quadratic problems with one measuring sensor per component, we derive the exact error trajectory of ADMM and a design that minimizes the total communication over all admissible graphs, penalties, and relaxation parameters. We also give a necessary and sufficient condition on the network for strict improvement over every common graph at high accuracy, and a settling time guarantee for overlapping measurements. For general sensing operators, we propose a polynomial time construction that preserves the original reconstruction objective. In 300 simulated radar configurations, the proposed method reduces communication by approximately 50\% on average relative to common graphs with a tuned scalar penalty. When the penalties of every edge and component are optimized independently on both sides, the average savings are 17.1\% on a ring lattice, 12.8\% on a small-world network, 4.5\% on a grid, and 3.3\% on a random geometric network.
\end{abstract}


\section{Introduction}
\label{sec:intro}

\IEEEPARstart{D}{istributed} imaging systems such as widely distributed radar arrays, radio interferometers, and multi-site sensor networks~\cite{murtada2023radar,carrillo2014purify} acquire partial observations of a common scene \(x\in\C^n\) across a network of \(N\) spatially separated sensors \(\Vcal=\{1,\dots,N\}\). Sensor \(i\in\Vcal\) collects noisy linear measurements
\[
  y_i=P_iFG_ix+\eta_i,
\]
where \(G_i=\diag(g_i)\) models the illumination or antenna sensitivity over the image pixels, \(F\) is the two-dimensional discrete Fourier transform, and \(P_i\) selects the spatial frequencies sampled by sensor \(i\). In many of these systems the raw measurements cannot be sent to a fusion center because of bandwidth limits or constraints on where the data may reside, and the sensors have to reconstruct the image within the network.

The alternating direction method of multipliers (ADMM)~\cite{boyd2011admm} is a standard solver for this setting. In its consensus form, the measurements remain at the sensors, every sensor keeps an estimate of the full image, and sensors exchange estimates only with their neighbors in a connected, undirected physical network \(\Gphys=(\Vcal,\Ephys)\). When bandwidth is scarce, the relevant cost is the number of real scalars sent over the physical links until the network reaches a target relative error \(\epsilon\). If coefficient \(r\) of the image is communicated over a connected subgraph \(\Ecal_r\subseteq\Ephys\) and the solver takes \(K_\epsilon\) iterations, this number is
\[
  \Bcal_\epsilon=4\Bigl(\sum_{r=1}^n|\Ecal_r|\Bigr)K_\epsilon,
\]
where the factor of four counts one complex scalar in each direction along every active link. A connected graph on \(N\) nodes has at least \(N-1\) edges. All designs that use spanning trees therefore have the same, minimal cost per iteration, whether the coefficients share one tree or use distinct trees, and differ only in the number of iterations \(K_\epsilon\).

Consider, for example, a rectangular grid whose sensors measure different Fourier bands. A common spanning tree removes links from the grid, and two sensors on either side of a removed link must exchange information through other sensors. A different tree can keep that link, but it has to omit another one. If we choose a tree separately for each coefficient, all shortest distances from its measuring sensor can be preserved without sending more values per iteration. In this paper, we study when this geometric advantage persists even if the ADMM penalties are optimized on the common graph.

\textbf{Related work:}
Many works select the parameters of ADMM so that a given iteration converges fast~\cite{ghadimi2015optimal,teixeira2013optimal,giselsson2017linear,ma2019tight}. It is also known that the primal-dual method of multipliers (PDMM) solves quadratic problems on a fixed tree in finitely many iterations~\cite{zhang2017pdmm}. In these works the graph is given. Here, the graph is a decision variable as well, and we compare the total number of transmitted scalars up to a prescribed error while allowing the common graph a different penalty for every edge and coefficient.

The network topology also enters the convergence analysis of decentralized ADMM~\cite{shi2014linear,franca2017topology}. An added link can accelerate convergence and still increase the total communication, so we charge for every active link at every iteration.

Different communication structures for different variables have been used in estimation network design~\cite{bianchi2024optimization} and in optimization with local domains~\cite{mota2015local}, where each node only needs the variables that enter its own objective. In our setting, by contrast, every sensor must recover every coefficient. Whether distinct trees are useful is then determined by where the coefficients are measured.

\textbf{Contributions:}
The main contributions of this paper are the following.
\begin{itemize}[leftmargin=2em]
  \item For a basis that separates the quadratic reconstruction and one measuring sensor per coefficient, we solve the joint graph and penalty design problem. We obtain the exact error at every node and iteration on any tree (Theorem~\ref{thm:binomial}), the minimum communication cost at every tolerance, and the networks on which it is strictly lower than that of the best common graph (Theorem~\ref{thm:optimal}).
  \item When several sensors measure a coefficient, we determine the exact time at which all estimates on a rooted tree settle for every admissible data vector, and select a root within a factor of two of the minimum uniform settling time (Theorem~\ref{thm:settle}).
  \item For general sensing operators, we propose an algorithm that constructs the trees from the local sensitivities and compares coordinate systems on a synthetic image, while the reconstruction uses the full operators (Algorithm~\ref{alg:spt}). In simulated radar imaging, we evaluate the effects of the topology and of the penalties separately.
\end{itemize}

The paper is organized as follows. Section~\ref{sec:model} presents the reconstruction problem and consensus ADMM with a separate graph for each coefficient. The communication cost and the design problem are given in Section~\ref{sec:problem}. The case of one measuring sensor per coefficient is solved in Section~\ref{sec:theory_bounds}, and the case of several measuring sensors is analyzed in Section~\ref{sec:several}. Section~\ref{sec:construction} treats general sensing operators. Numerical results are given in Section~\ref{sec:experiments} and discussed in Section~\ref{sec:discussion}, and conclusions are drawn in Section~\ref{sec:conclusion}. \ifarxiv All proofs are in Appendices~\ref{app:model}--\ref{app:construction}. Further examples and tables are in Appendices~\ref{sup:examples}--\ref{sup:tables}.\else All proofs are in the appendices. Further examples and tables are in the Supplementary Material.\fi

\textbf{Notation:}
The conjugate transpose of a matrix \(A\) is \(A^*\), and \(I_n\) is the \(n\times n\) identity matrix. We write \(\diag(a)\) for the diagonal matrix with the entries of \(a\) on its diagonal, \(\one_N\) for the all-one vector of length \(N\), and \(\one_{\{\cdot\}}\) for the indicator of an event. The number of elements of a set \(\Scal\) is \(|\Scal|\), and \(\odot\) is the entrywise product. For a connected graph with edge set \(\Ecal\), \(\dist_{\Ecal}(i,j)\) is the number of edges on a shortest path between \(i\) and \(j\), and \(\dist_{\Ecal}(i,\Scal)=\min_{j\in\Scal}\dist_{\Ecal}(i,j)\).

\section{System Model and Decentralized ADMM}
\label{sec:model}

In this section, we describe the reconstruction problem and its solution by edge-copy ADMM on one shared graph. We then let each coefficient use a graph of its own and give the condition under which the iteration splits into independent scalar problems. This condition is assumed in Sections~\ref{sec:theory_bounds} and~\ref{sec:several}.

\subsection{Distributed Sensing and Centralized Ridge Reconstruction}

Let \(x^\natural\in\C^n\) denote the unknown image, with its \(n\) pixels arranged as a vector. Sensor \(i\) acquires \(m_i=|\Omega_i|\) complex measurements
\begin{equation}
  y_i=A_ix^\natural+\eta_i,\qquad A_i=P_iFG_i,\qquad \eta_i\sim\mathcal N_{\C}(0,\sigma_i^2I_{m_i}).
  \label{eq:measurement}
\end{equation}
The diagonal matrix \(G_i=\diag(g_i)\) multiplies each pixel by the spatial sensitivity of sensor \(i\), the unitary matrix \(F\) applies the two-dimensional discrete Fourier transform, and each row of \(P_i\) selects one distinct frequency in \(\Omega_i\). The sets \(\Omega_i\) of different sensors may overlap. Radar apertures and antenna patterns can vary together~\cite{murtada2023radar}, whereas in parallel MRI the receiver coils typically share a sampling mask and differ in their spatial sensitivities~\cite{zbontar2018fastmri}. The noise is independent and circularly symmetric with \(\mathbb E[\eta_i\eta_i^*]=\sigma_i^2I_{m_i}\).

For a ridge parameter \(\alpha>0\), the centralized reference is
\begin{equation}
  x^\star=\argmin_{x\in\C^n}\Bigl\{\sum_{i=1}^N\frac{\|A_ix-y_i\|_2^2}{2\sigma_i^2}+\frac\alpha2\|x\|_2^2\Bigr\}.
  \label{eq:central}
\end{equation}
The inverse variances give more precise measurements greater weight, and the ridge term makes the solution unique even if some image directions are unobserved. Define
\begin{equation}
  H_i=\sigma_i^{-2}A_i^*A_i=\sigma_i^{-2}G_i^*F^*P_i^*P_iFG_i,\qquad b_i=\sigma_i^{-2}A_i^*y_i.
  \label{eq:info}
\end{equation}
The local curvature \(H_i\) depends only on the sensing geometry and the noise level. The vector \(b_i\) depends on the measurements and remains at sensor \(i\).

\subsection{Consensus ADMM on a Shared Graph}

To reconstruct \(x^\star\) without collecting the data, sensor \(i\) maintains its own estimate \(x_i\in\C^n\). We first describe a conventional implementation in which every component of the image uses the same connected spanning support \(\Ecal_0\subseteq\Ephys\). Splitting the ridge term equally among the sensors gives, up to constants, the local objective \(f_i(x_i)=\frac12x_i^*(H_i+\frac\alpha NI_n)x_i-\Real(b_i^*x_i)\) and the distributed problem
\begin{equation}
  \min_{\{x_i\}}\ \sum_if_i(x_i)\quad\text{subject to}\quad x_i=x_j,\ (i,j)\in\Ecal_0.
  \label{eq:common_consensus}
\end{equation}
Connectivity enforces a common image, at which the sum of the local objectives equals the objective in~\eqref{eq:central} up to constants.

For each edge \(e=(i,j)\), introduce a shared copy \(z_e\) and replace \(x_i=x_j\) by \(x_i=z_e\) and \(x_j=z_e\). Let \(\tau_e>0\) denote the penalty and \(u_{ae}\) the scaled dual at endpoint \(a\in\{i,j\}\). The scaled augmented Lagrangian is
\begin{equation}
  \mathcal L(x,z,u)=\sum_if_i(x_i)+\sum_{e\in\Ecal_0}\frac{\tau_e}2\sum_{a\in e}\bigl(\|x_a-z_e+u_{ae}\|_2^2-\|u_{ae}\|_2^2\bigr),
  \label{eq:common_lagrangian}
\end{equation}
where \(a\in e\) indexes the two endpoints. Starting from zero, ADMM minimizes first over the node estimates and then over the edge copies, followed by a dual update~\cite{boyd2011admm}. With \(\mathcal J_i=\{e\in\Ecal_0:i\in e\}\), the three steps are
\begin{align}
  \Bigl[H_i+\Bigl(\frac\alpha N+\sum_{e\in \mathcal J_i}\tau_e\Bigr)I_n\Bigr]x_i^{k+1}&=b_i+\sum_{e\in \mathcal J_i}\tau_e(z_e^k-u_{ie}^k),\label{eq:common_node}\\
  z_e^{k+1}&=\tfrac12\sum_{a\in e}(x_a^{k+1}+u_{ae}^k),\label{eq:edge_update}\\
  u_{ae}^{k+1}&=u_{ae}^k+x_a^{k+1}-z_e^{k+1},\qquad a\in e.\label{eq:dual_update}
\end{align}
The two duals on each edge sum to zero after every update, so the edge copy is the average of the two new images. Each endpoint sends its current estimate to the other and computes the edge average and its own dual locally. Neither the duals nor the measured data are transmitted.

\subsection{Coefficient-Specific Communication and Exact Decomposition}
\label{sec:coords}

In~\eqref{eq:common_consensus}, every image component travels over the same links. However, a sensor may measure one Fourier band and miss another, or be sensitive to one spatial region and only weakly sensitive elsewhere. We therefore allow different pairs of neighbors to exchange different Fourier coefficients, pixels, or, more generally, coordinates of a chosen orthonormal basis.

Fix \(U=[v_1,\dots,v_n]\) with \(U^*U=I_n\), write \(x_i=U\xi_i\), so that \(\xi_{i,r}=v_r^*x_i\), and define \(\widetilde H_i=U^*H_iU\), \(c_i=U^*b_i\), and \(\widehat\xi=U^*x^\star\). The local data curvature along direction \(v_r\) is
\begin{equation}
  h_{i,r}=[\widetilde H_i]_{rr}=v_r^*H_iv_r=\sigma_i^{-2}\|A_iv_r\|_2^2.
  \label{eq:profile}
\end{equation}
If \(h_{i,r}=0\), then \(A_iv_r=0\) and \(c_{i,r}=0\), so sensor \(i\)'s measurements do not depend on coordinate \(r\). Write \(\Scal_r=\{i:h_{i,r}>0\}\) for the measuring sensors of coordinate \(r\). We speak of \emph{exclusive ownership} when each \(\Scal_r\) consists of a single sensor \(s(r)\), the \emph{owner} of \(r\).

A change of basis does not change the links. We now choose a connected spanning support \(\Ecal_r\subseteq\Ephys\) for each coordinate and solve
\begin{equation}
  \begin{aligned}
  \min_{\{\xi_i\}}\ &\sum_i\Bigl[\tfrac12\xi_i^*\bigl(\widetilde H_i+\tfrac\alpha NI_n\bigr)\xi_i-\Real(c_i^*\xi_i)\Bigr]\\
  \text{subject to}\ \ &\xi_{i,r}=\xi_{j,r},\quad(i,j)\in\Ecal_r,\ r=1,\dots,n.
  \end{aligned}
  \label{eq:decentral}
\end{equation}
Connectivity gives agreement at every coordinate, and since \(U\) is unitary, all nodes recover the same image \(x^\star\) at the solution.

For \(e\in\Ecal_r\), let \(z_{e,r}\), \(u_{ie,r}\), and \(\tau_{e,r}>0\) denote the scalar copy, scaled dual, and penalty, and set \(\tau_{e,r}=0\) for \(e\notin\Ecal_r\). With \(W_e=\diag(\tau_{e,1},\dots,\tau_{e,n})\), the node update~\eqref{eq:common_node} becomes
\begin{equation}
  \Bigl(\widetilde H_i+\frac\alpha NI_n+\sum_{e\ni i}W_e\Bigr)\xi_i^{k+1}=c_i+\sum_{e\ni i}W_e(z_e^k-u_{ie}^k),
  \label{eq:node_update_general}
\end{equation}
where only the entries \(r\) with \(e\in\Ecal_r\) cross edge \(e\). Orient each edge \(e=(i,j)\) for bookkeeping and put \(v_{e,r}^k=u_{ie,r}^k=-u_{je,r}^k\). For relaxation \(0<\omega\le2\), substitute \(\omega\xi_{a,r}^{k+1}+(1-\omega)z_{e,r}^k\) for each endpoint value in~\eqref{eq:edge_update} and~\eqref{eq:dual_update}. The updates on each active coordinate are then
\begin{equation}
  \begin{aligned}
  z_{e,r}^{k+1}&=(1-\omega)z_{e,r}^k+\tfrac\omega2\bigl(\xi_{i,r}^{k+1}+\xi_{j,r}^{k+1}\bigr),\\
  v_{e,r}^{k+1}&=v_{e,r}^k+\tfrac\omega2\bigl(\xi_{i,r}^{k+1}-\xi_{j,r}^{k+1}\bigr).
  \end{aligned}
  \label{eq:relaxed}
\end{equation}
Plain ADMM uses \(\omega=1\), and for \(0<\omega<2\) the usual relaxed ADMM convergence result applies~\cite{eckstein1992douglas}. At \(\omega=2\) the iteration takes the Peaceman--Rachford form; we establish its convergence for specific trees and penalties in Sections~\ref{sec:theory_bounds} and~\ref{sec:several}.

The edge updates act on one coordinate at a time, but the node solve~\eqref{eq:node_update_general} can still mix coordinates through the off-diagonal entries of \(\widetilde H_i\). Coefficients that are routed separately are therefore not necessarily solved independently. They are if the chosen basis diagonalizes every local curvature.

Such a basis exists in two limits of the sensing model. Under uniform illumination, \(G_i=I_n\), taking \(U=F^*\) gives \(FH_iF^*=\sigma_i^{-2}P_i^*P_i=\sigma_i^{-2}\diag_r(\one_{\{r\in\Omega_i\}})\), and the independent quantities are Fourier coefficients. Under complete sampling, \(P_i=I_n\), taking \(U=I_n\) gives \(H_i=\sigma_i^{-2}\diag(|g_i|^2)\), and they are pixels. Exclusive ownership additionally requires that the frequency masks or the spatial supports, respectively, partition the coordinates. The following proposition states that in such a basis the reconstruction and its ADMM updates split into scalar problems, one per coordinate.

\begin{proposition}
\label{prop:separation}
Suppose \(U^*H_iU=\diag(h_{i,1},\dots,h_{i,n})\) for every sensor. Then~\eqref{eq:decentral} and its ADMM updates separate into \(n\) scalar consensus problems. With \(g_{i,r}=h_{i,r}+\alpha/N\) and \(\mathcal J_{i,r}=\{e\in\Ecal_r:i\in e\}\), the node update and the centralized coefficient are
\begin{equation}
  \xi_{i,r}^{k+1}=\frac{c_{i,r}+\sum_{e\in \mathcal J_{i,r}}\tau_{e,r}(z_{e,r}^k-u_{ie,r}^k)}{g_{i,r}+\sum_{e\in \mathcal J_{i,r}}\tau_{e,r}},\qquad
  \widehat\xi_r=\frac{\sum_ic_{i,r}}{\sum_ig_{i,r}}=\frac{\sum_ic_{i,r}}{\alpha+\sum_ih_{i,r}}.
  \label{eq:node_update}
\end{equation}
\end{proposition}

The proof is given in Appendix~\ref{app:separation}.

\section{Sensing-Aware Graph Design Problem}
\label{sec:problem}

The supports \(\Ecal_r\), the penalties \(\tau_{e,r}\), and the relaxation \(\omega\) in Section~\ref{sec:model} are free. In this section, we define the cost by which we compare their choices and state the design problem.

A design \(\Phi=(\{\Ecal_r\},\{\tau_{e,r}\},\omega)\) specifies which physical links carry each coefficient and how the iteration uses them. All designs start from zero and use fixed supports, positive penalties, and a common relaxation parameter \(0<\omega\le2\).

\subsection{Communication Metric and Scope}
\label{sec:formulation}

We measure the relative error of the network and of each coefficient by
\begin{equation}
  E^k=\frac{\bigl(\sum_{i=1}^N\|\xi_i^k-\widehat\xi\|_2^2\bigr)^{1/2}}{\sqrt N\,\|\widehat\xi\|_2},\qquad
  E_r^k=\frac{\|\xi_{\cdot,r}^k-\one_N\widehat\xi_r\|_2}{\sqrt N\,|\widehat\xi_r|}.
  \label{eq:error}
\end{equation}
In the separable theory, let \(\mathcal A=\{r:\widehat\xi_r\ne0\}\ne\varnothing\) be the active coefficients. We require all of them to meet the tolerance at the same iteration,
\[
  K_\epsilon(\Phi)=\min\bigl\{k\ge1:\max_{r\in\mathcal A}E_r^k\le\epsilon\bigr\}.
\]
In coupled experiments the stopping criterion is instead \(E^k\le\epsilon\), which measures the error of the whole image. A design that never reaches its target has infinite cost. Each active edge carries two real scalars in each direction per iteration, and all \(n\) coefficients continue to communicate until the common stopping time, so the total is
\begin{equation}
  \Bcal_\epsilon=4\Bigl(\sum_{r=1}^n|\Ecal_r|\Bigr)K_\epsilon.
  \label{eq:budget}
\end{equation}
This counts reconstruction traffic. Any initial dissemination of sensing metadata is accounted for separately and can be shared across frames with fixed geometry.

Throughout, we study full-copy consensus, in which the measurements stay at the sensors and every sensor needs the whole image. When local domains contain exact zeros or the data may be relayed, partial consensus or direct aggregation can be cheaper; Section~\ref{sec:exp_formulation} quantifies both.

\subsection{Design Classes and Objective}
\label{sec:classes}

We consider two classes of designs over \(\Gphys\). In the \emph{coefficient-specific class} \(\Fspec\), each coordinate \(r\) has its own connected spanning support \(\Ecal_r\subseteq\Ephys\) and penalties \(\{\tau_{e,r}>0\}_{e\in\Ecal_r}\). In the \emph{common-graph class} \(\Fcom\subseteq\Fspec\), all coordinates share one connected spanning support \(\Ecal_r=\Ecal_0\), while the penalties \(\tau_{e,r}\) can still be chosen independently for every edge and coordinate. The two classes thus have the same freedom in the penalties and the relaxation and differ only in the supports.

Every design has to keep each coordinate connected, and a spanning tree does so with the fewest links. The next lemma states the resulting lower bound on the number of scalars sent per iteration. It implies that coefficient-specific trees can save communication over a common tree only through the iteration count.

\begin{lemma}
\label{lem:payload}
Every design in \(\Fspec\) satisfies \(\sum_{r=1}^n|\Ecal_r|\ge n(N-1)\), with equality if and only if every \(\Ecal_r\) is a spanning tree.
\end{lemma}

The proof is given in Appendix~\ref{app:payload}.

We refer to \(4\sum_r|\Ecal_r|\) as the payload. The design problem is to minimize the product of the payload and the iteration count.

\begin{problem}
\label{prob:main}
For a fixed coordinate system \(U\), physical network, and sensing model, determine
\begin{equation}
  \Bcal_j^\star(\epsilon)=\inf_{\Phi\in\mathfrak F_j}4\Bigl(\sum_{r=1}^n|\Ecal_r|\Bigr)K_\epsilon(\Phi),\qquad j\in\{\mathrm{spec},\mathrm{com}\}.
  \label{eq:design_problem}
\end{equation}
Find an optimal design in \(\Fspec\) and characterize when \(\Gamma(\epsilon)=\Bcom(\epsilon)/\Bspec(\epsilon)>1\).
\end{problem}


\section{Optimal Communication with One Measuring Sensor}
\label{sec:theory_bounds}

Consider a \(4\times4\) grid of sensors. A spanning tree uses 15 of the 24 physical links, and even the best spanning tree increases the diameter from six hops to seven. A common graph must then either compensate for the longer route by tuning the ADMM penalties or keep more links and save enough iterations to pay for them. In this section, we show that neither is possible at high accuracy when each coefficient is measured by one sensor and every sensor measures at least one nonzero coefficient.

We solve Problem~\ref{prob:main} under the exact decomposition of Proposition~\ref{prop:separation} and exclusive ownership,
\[
  h_{i,r}=\kappa_r\one_{\{i=s(r)\}},\qquad \kappa_r>0.
\]
Let \(\Ocal=\{s(r):r\in\mathcal A\}\) be the set of active owners. The construction uses all owners; the active set enters only the error analysis. In Section~\ref{sec:bounds}, we bound both factors of the budget~\eqref{eq:budget} from below for every design. The tree and the penalties we propose are given in Section~\ref{sec:primitives}, and their exact error is derived in Section~\ref{sec:theory_exact}. Section~\ref{sec:optimal} shows that the bounds are attained, and Section~\ref{sec:dominance} considers other values of the relaxation.

\subsection{Two Lower Bounds on Communication}
\label{sec:bounds}

Lemma~\ref{lem:payload} bounds the number of links per iteration. To bound the number of iterations, note that at the first node update only the measuring sensor has a data term, and that each later exchange can carry its influence across at most one more edge. An estimate therefore stays at zero until the iteration count exceeds its distance from the measuring sensors, and every such estimate contributes to the error. The following statement also covers several measuring sensors, which we need in Section~\ref{sec:several}.

\begin{lemma}
\label{lem:propagation}
For any separable instance, including several measuring sensors, let \(\delta_{i,r}=\dist_{\Ecal_r}(i,\Scal_r)\) and \(n_r(k;\Ecal_r)=|\{i:\delta_{i,r}\ge k\}|\). For \(r\in\mathcal A\), any positive penalties, and \(0<\omega\le2\),
\begin{equation}
  \delta_{i,r}\ge k\ \Longrightarrow\ \xi_{i,r}^k=0,\qquad\text{and hence}\qquad (E_r^k)^2\ge n_r(k;\Ecal_r)/N.
  \label{eq:prop_bound}
\end{equation}
\end{lemma}

The proof is given in Appendix~\ref{app:propagation}.

With one owner, the relevant distance is the distance from that owner. Write \(u_s(k;\Ecal)=|\{i\in\Vcal:\dist_{\Ecal}(i,s)\ge k\}|\) for the number of sensors that cannot yet have received information from \(s\) at iteration \(k\). Even if every other sensor were exact, at most \(N\epsilon^2\) sensors may remain unreached for each active owner. The first iteration at which this is possible on \(\Ecal\) is
\begin{equation}
  \kappa_\epsilon(\Ecal)=\min\bigl\{k\ge1:\max_{s\in\Ocal}u_s(k;\Ecal)\le N\epsilon^2\bigr\}.
  \label{eq:kappa}
\end{equation}
Deleting physical links cannot shorten any route, so \(u_{s(r)}(k;\Ecal_r)\ge u_{s(r)}(k;\Ephys)\) for every \(r\), even when the supports differ. Combining the two bounds gives, for every design in \(\Fspec\),
\begin{equation}
  \Bcal_\epsilon\ \ge\ \underbrace{4n(N-1)}_{\text{minimum payload}}\ \underbrace{\kappa_\epsilon(\Ephys)}_{\text{propagation bound}}.
  \label{eq:joint_floor}
\end{equation}
A design attains~\eqref{eq:joint_floor} only if it uses a tree for every coefficient and if the estimates are sufficiently accurate by iteration \(\kappa_\epsilon(\Ephys)\). The bound does not guarantee this accuracy, since a sensor that has received information may still be far from the target. Both the trees and the penalties therefore have to be chosen with care.

\subsection{Shortest Path Trees and Subtree Curvature Penalties}
\label{sec:primitives}

For each coefficient \(r\), run a breadth-first search from \(s(r)\) on the physical graph. The resulting shortest path tree \(\Tcal_r\) uses \(N-1\) edges and preserves all distances from its owner,
\[
  \dist_{\Tcal_r}(i,s(r))=\dist_{\Gphys}(i,s(r)),\qquad i\in\Vcal,
\]
and hence the earliest possible arrival times. It remains to choose penalties for which the estimates are exact upon arrival. Finally, orienting the tree away from \(s(r)\), removing the edge \(f=(p,q)\) from parent \(p\) to child \(q\) separates the tree into two components, we write \(\sub(q)\) for the component containing \(q\), including \(q\) itself.

\begin{definition}
\label{def:subtree}
The penalty on \(f=(p,q)\) is proportional to the sum of the local curvatures on the child side of \(f\),
\[
  S_r(q)=\sum_{i\in\sub(q)}g_{i,r},\qquad \tau_{f,r}=\theta S_r(q),\qquad \theta>0.
\]
\end{definition}

\begin{figure}[t]
\centering
\includegraphics[width=0.8\linewidth]{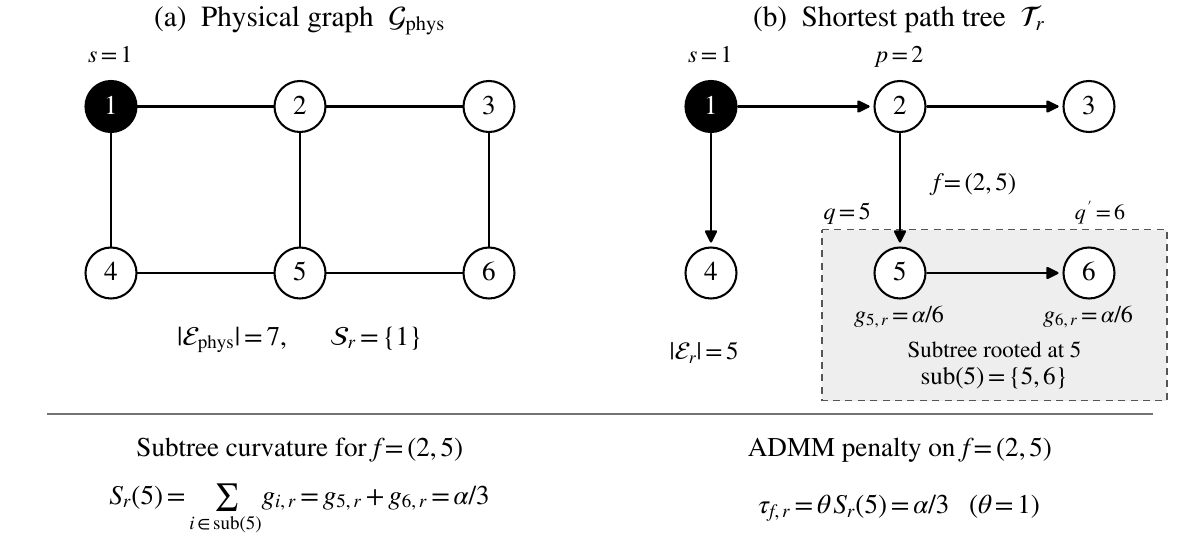}
\caption{Sensor 1 alone measures frequency \(r\). Removing links \((4,5)\) and \((3,6)\) preserves all distances from sensor 1. Arrows point from parent to child; exchanges are bidirectional. Removing \(f=(2,5)\) isolates the shaded subtree. Each shaded sensor contributes only \(\alpha/6\), giving \(S_r(5)=\alpha/3\) and \(\tau_{f,r}=\alpha/3\) at \(\theta=1\).}
\label{fig:spt_grid}
\end{figure}

Fig.~\ref{fig:spt_grid} illustrates this design, which we denote by \(\SPT\). Summing over the children \(q'\) of \(q\) gives the identity
\begin{equation}
  S_r(q)=g_{q,r}+\sum_{q'}S_r(q'),
  \label{eq:subtree}
\end{equation}
so at \(\theta=1\) each parent penalty equals the local curvature plus all child penalties. Section~\ref{sec:theory_exact} shows that this balance makes the estimates exact upon arrival. The scale \(\theta\) also affects the error. On the tree of Fig.~\ref{fig:spt_grid} with \(\omega=2\), \(c_{1,r}=10\), and \(g=(5,1,1,1,1,1)\), the first source estimate is \(10/(5+5\theta)\). This is exact at \(\theta=1\) but equals \(1.6\) times the target at \(\theta=1/4\), although information reaches every sensor at the same iterations in both cases (Fig.~\ref{fig:scale}\insupp{}). We therefore set \(\theta=1\) in the theory.

\subsection{Exact Error on a Tree}
\label{sec:theory_exact}

We now compute the error of this penalty rule at every node and iteration, for an arbitrary tree rooted at the owner and any relaxation. Zhang, Kleijn, and Heusdens showed that PDMM, with edge parameters given by a recursion over the tree that reduces for scalar consensus to the subtree curvature rule, solves a quadratic problem on a tree in finitely many iterations~\cite{zhang2017pdmm}. PDMM is Peaceman--Rachford splitting applied to a lifted dual problem~\cite{sherson2019pdmm}, and the Douglas--Rachford iteration that underlies ADMM averages a Peaceman--Rachford step with the identity~\cite{davis2017faster}. In their result, the message sent toward the root loses its redundant part. With a single source at the root, this message vanishes entirely, for every \(\omega\), and the error obeys a recurrence in depth alone.

\begin{lemma}
\label{lem:recurrence}
Let coefficient \(r\) have a single informative node, \(\Scal_r=\{s\}\) with \(c_{s,r}\ne0\), and let the other curvatures \(g_{i,r}>0\) be arbitrary. Let \(\Tcal\) be any spanning tree rooted at \(s\) with the subtree curvature rule at \(\theta=1\), let \(d_i=\dist_{\Tcal}(i,s)\), and run~\eqref{eq:node_update} and~\eqref{eq:relaxed} from zero with any \(\omega\in(0,2]\).
\begin{enumerate}[label=(\alph*),leftmargin=2em]
  \item On every edge \(e=(p,q)\) from parent \(p\) to child \(q\) and for every \(k\ge0\), \(v_{e,r}^k=z_{e,r}^k\). Hence the message \(z_{e,r}^k-v_{e,r}^k\) that \(p\) receives from its child side is zero.
  \item For \(k\ge1\), the relative error \(1-\xi_{i,r}^k/\widehat\xi_r=e(d_i,k)\) depends only on the depth \(d_i\). It satisfies \(e(0,k)=0\) for \(k\ge1\), \(e(d,1)=1\) for \(d\ge1\), and
  \begin{equation}
    e(d,k+1)=\Bigl(1-\frac\omega2\Bigr)e(d,k)+\frac\omega2\,e(d-1,k),\qquad d\ge1,\ k\ge1.
    \label{eq:recurrence}
  \end{equation}
\end{enumerate}
\end{lemma}

The proof is given in Appendix~\ref{app:recurrence}.

The recurrence~\eqref{eq:recurrence} describes a front that advances one hop with weight \(\omega/2\) and stays in place with weight \(1-\omega/2\) at each iteration, so its solution is a binomial tail. For integers \(m,d\ge0\), let
\begin{equation}
  T_m^\omega(d)=\Pr\bigl[\Bin(m,\tfrac\omega2)\le d-1\bigr],\qquad T_m^\omega(0)=0.
  \label{eq:binomial_tail}
\end{equation}
The following theorem states that this tail is the relative error at depth \(d\) after \(m+1\) iterations. In particular, the error depends only on \(\omega\) and on the depths of the tree seen from \(s\), and not on the measurement precision, the ridge weight, or the data.

\begin{figure}[t]
\centering
\includegraphics[width=0.78\linewidth]{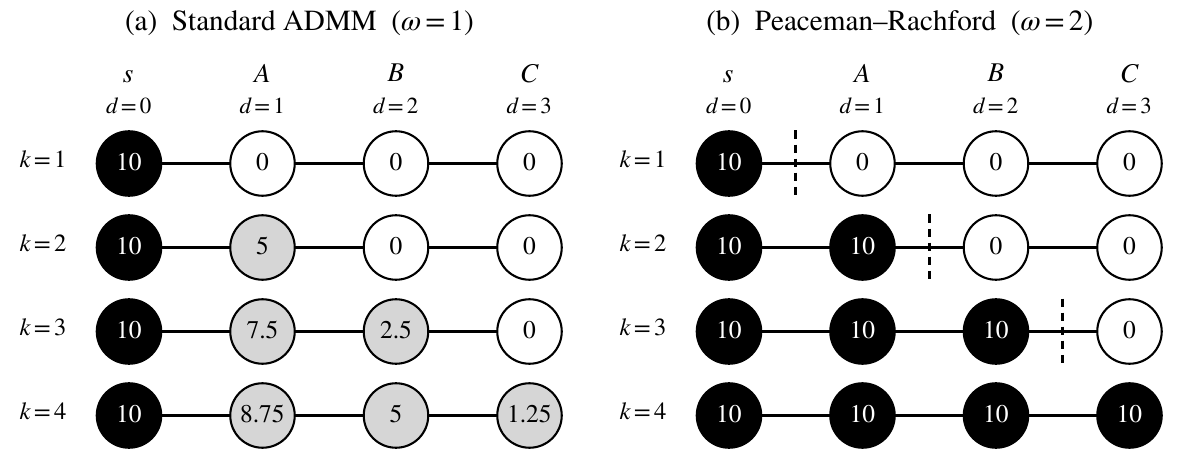}
\caption{Propagation of the estimates \(\xi_{i,r}^k\) from a single measuring sensor \(s\) with \(\widehat\xi_r=10\), zero initialization, and subtree curvature penalties at \(\theta=1\). Each row shows one iteration of~\eqref{eq:bin_error}. (a) For \(\omega=1\), the binomial front spreads as its mean advances by half a hop per iteration. (b) For \(\omega=2\), the front advances exactly one hop per iteration. The dashed lines separate sensors with exact estimates (black) from those still at zero (white).}
\label{fig:front}
\end{figure}

At \(\omega=2\) the binomial variable is deterministic and \(T_{k-1}^2(d)=\one_{\{d\ge k\}}\). A node at depth \(d\) is then exact from iteration \(d+1\), the first iteration at which its estimate can depend on the source. Fig.~\ref{fig:front} shows the difference on the path \(s,A,B,C\). Sensor \(C\) is three hops from \(s\), so by Lemma~\ref{lem:propagation} its estimate remains zero through iteration 3 for every design. At iteration 4, plain ADMM gives 1.25, whereas Peaceman--Rachford relaxation gives the exact value 10.

\begin{theorem}
\label{thm:binomial}
Under the assumptions of Lemma~\ref{lem:recurrence}, for every node \(i\) and every \(k\ge1\),
\begin{equation}
  \xi_{i,r}^k=\widehat\xi_r\bigl(1-T_{k-1}^\omega(d_i)\bigr),\qquad\text{and therefore}\qquad (E_r^k)^2=\frac1N\sum_{i\in\Vcal}T_{k-1}^\omega(d_i)^2.
  \label{eq:bin_error}
\end{equation}
\end{theorem}

The proof is given in Appendix~\ref{app:binomial}.

On a shortest path tree, the depths in~\eqref{eq:bin_error} are physical distances, which gives the iteration count of \(\SPT\) before any data are acquired. At \(\omega=2\) this count is the propagation bound itself.

\begin{corollary}
\label{cor:hitting}
Assume exclusive ownership and \(\theta=1\). With \(\omega=2\), \(K_\epsilon(\SPT)=\kappa_\epsilon(\Ephys)\) for every \(\epsilon\in(0,1)\). With \(\omega=1\),
\begin{equation}
  K_\epsilon(\SPT)=\min\Bigl\{k\ge1:\max_{s\in\Ocal}\sum_iT_{k-1}^1\bigl(\dist_{\Gphys}(i,s)\bigr)^2\le N\epsilon^2\Bigr\}.
  \label{eq:spt_hitting}
\end{equation}
\end{corollary}

The proof is given in Appendix~\ref{app:hitting}.

\subsection{Minimum Communication and the Cost of a Common Graph}
\label{sec:optimal}

\begin{figure}[t]
\centering
\includegraphics[width=0.74\linewidth,trim=0 221 0 58,clip]{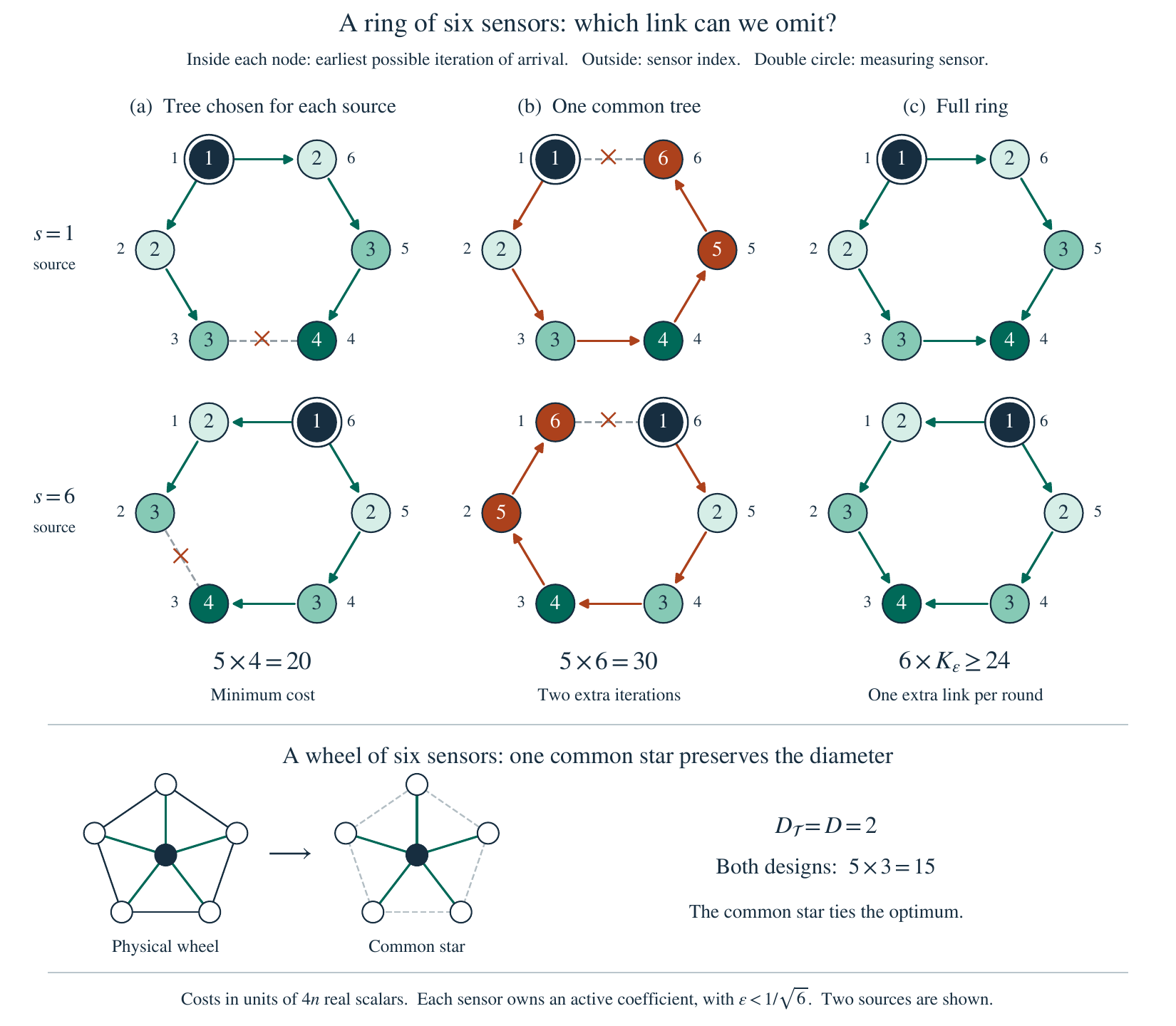}
\caption{Omitting a link of a six-sensor ring. Numbers inside the nodes give the earliest possible iteration of arrival, numbers outside give the sensor index, and double circles mark the measuring sensor. Each row shows a different source. Arrows trace the earliest propagation routes, and crosses mark omitted links. Every sensor owns an active coefficient and \(\epsilon<1/\sqrt6\). In units of \(4n\) real scalars, (a) separate trees cost 20, (b) the best common tree costs 30, and (c) the full ring costs at least 24.}
\label{fig:ring_wheel}
\end{figure}

Corollary~\ref{cor:hitting} shows that \(\SPT\) meets the propagation bound, and Lemma~\ref{lem:payload} that it meets the payload bound. This solves Problem~\ref{prob:main} for coefficient-specific designs. For a common graph, the limiting quantity is the diameter, which tuning cannot change. Let \(D\) be the diameter of \(\Gphys\) and \(D_{\Tcal}\) the smallest diameter of any of its spanning trees. If \(D_{\Tcal}>D\), a common graph must either accept a longer route or use more links in every iteration. Fig.~\ref{fig:ring_wheel} shows this on a ring of six sensors, where \(D=3\) and \(D_{\Tcal}=5\): deleting the same link for every coefficient forces its endpoints to communicate along the remaining five links. On a wheel, the hub connects every pair of outer sensors in at most two hops even after all rim links are removed, so \(D_{\Tcal}=D=2\) and a common star costs no more than separate trees.

On the \(4\times4\) grid, \(D=6\) and \(D_{\Tcal}=7\). When every sensor owns an active coefficient and \(\epsilon<N^{-1/2}\), in units of \(4n\) real scalars, the owner trees cost \(15\cdot7=105\), while the best common tree costs \(15\cdot8=120\). Retaining a cycle requires at least \(16\cdot7=112\). Thus the optimal common budget lies between 112 and 120; the argument does not require a cyclic support to attain 112. Table~\ref{tab:diam} gives the corresponding ratios for other networks, with \(D_{\Tcal}\) computed from the absolute center~\cite{hassin1995mdst}. These observations hold in general. Part (a) of the following theorem gives the minimum budget, part (b) bounds the cost of using one common graph, and part (c) characterizes the networks on which a common graph is strictly more expensive.

\begin{table*}[t]
\centering
\caption{Diameters and Communication Ratio of the Best Common Tree}
\label{tab:diam}
\footnotesize
\begin{tabular}{lrrrrr}
\toprule
network & \(N\) & \(|\Ephys|\) & \(D\) & \(D_{\Tcal}\) & \((D_{\Tcal}+1)/(D+1)\)\\
\midrule
ring lattice (degree 4) & 16 & 32 & 4 & 8 & 1.80\\
small world & 16 & 32 & 4 & 5 & 1.20\\
\(4\times4\) grid & 16 & 24 & 6 & 7 & 1.14\\
random geometric & 16 & 49 & 3 & 4 & 1.25\\
ring & 16 & 16 & 8 & 15 & 1.78\\
complete & 8 & 28 & 1 & 2 & 1.50\\
\bottomrule
\end{tabular}
\tabnote{Ratio of the communication of the best common spanning tree to that of \(\SPT\) at high accuracy when every node owns a coordinate (Theorem~\ref{thm:optimal}(c)), with \(\omega=2\) on both sides. Common supports with cycles cost at least \(N/(N-1)\) times the budget of \(\SPT\), so the optimum over all common graphs can be smaller than the cost of the best tree.}
\end{table*}. 

\begin{theorem}
\label{thm:optimal}
Assume exact scalar decomposition, exclusive ownership, zero initialization, and \(0<\epsilon<1\). Let \(D=\diam(\Gphys)\), and let \(D_{\Tcal}\) be the minimum diameter among its spanning trees.
\begin{enumerate}[label=(\alph*),leftmargin=2em]
  \item Among all designs in \(\Fspec\), the owner-rooted shortest path trees with \(\theta=1\) and \(\omega=2\) attain
  \begin{equation}
    \Bspec(\epsilon)=4n(N-1)\,\kappa_\epsilon(\Ephys).
    \label{eq:optimum}
  \end{equation}
  \item Every design on a common support \(\Ecal_0\) costs at least \(4n|\Ecal_0|\kappa_\epsilon(\Ecal_0)\), and equality is attainable on every common spanning tree. Consequently,
  \begin{equation}
    4n\min_{\Ecal_0}|\Ecal_0|\,\kappa_\epsilon(\Ecal_0)\ \le\ \Bcom(\epsilon)\ \le\ 4n(N-1)\min_{\Tcal}\kappa_\epsilon(\Tcal),
    \label{eq:common}
  \end{equation}
  where the minima range over connected supports and spanning trees, respectively.
  \item Suppose every sensor owns an active coefficient and \(\epsilon<N^{-1/2}\). Then \(\Bspec(\epsilon)=4n(N-1)(D+1)\), and
  \[
    \Bspec(\epsilon)<\Bcom(\epsilon)\quad\Longleftrightarrow\quad D_{\Tcal}>D,
  \]
  in which case
  \begin{equation}
    \min\Bigl\{\frac{D_{\Tcal}+1}{D+1},\,\frac N{N-1}\Bigr\}\ \le\ \Gamma(\epsilon)\ \le\ \frac{D_{\Tcal}+1}{D+1}.
    \label{eq:gain}
  \end{equation}
\end{enumerate}
\end{theorem}

The proof is given in Appendix~\ref{app:optimal}.

\subsection{The Same Penalty Rule at Every Relaxation}
\label{sec:dominance}

Theorem~\ref{thm:optimal} uses \(\omega=2\), whereas most experiments in Section~\ref{sec:experiments} use plain ADMM, \(\omega=1\). Theorem~\ref{thm:binomial} holds for every \(\omega\), and its error increases with depth. Under one penalty rule, a shortest path tree of the owner is therefore never worse than a common tree, whatever the relaxation. Fig.~\ref{fig:routes}\insupp{} shows an example in which the shorter tree settles in four iterations instead of six.

This comparison fixes the penalty rule, so it does not rule out that a common graph with freely optimized penalties matches or beats \(\SPT\) when \(\omega<2\). Section~\ref{sec:experiments} shows that this can happen at high accuracy and on networks of small diameter. At \(\omega=2\) this is excluded under the conditions of Theorem~\ref{thm:optimal}(c) when \(D_{\Tcal}>D\), because the common graph then needs a longer route or more links.

\begin{proposition}
\label{thm:dominance}
Assume exclusive ownership, and use the subtree rule with \(\theta=1\) for every tree and the same \(\omega\in(0,2]\) on both sides. For every common spanning tree \(\Tcal\subseteq\Ephys\), every coefficient \(r\in\mathcal A\), and every \(k\ge1\), \(E_r^k(\Tcal)\ge E_r^k(\Tcal_{s(r)})\), where \(\Tcal_{s(r)}\) is the shortest path tree of the owner. Hence \(\Bcal_\epsilon(\Tcal)\ge\Bcal_\epsilon(\SPT)\) for every \(\epsilon\in(0,1)\). If \(\Gphys\) is not a tree and every node owns a coefficient with \(\widehat\xi_r\ne0\), some such coefficient has strict inequality at \(k=2\), and at every \(k\ge2\) when \(\omega<2\).
\end{proposition}

The proof is given in Appendix~\ref{app:dominance}.

\section{Several Measuring Sensors: Settling Time and Root Selection}
\label{sec:several}

In Section~\ref{sec:theory_bounds}, each tree is rooted at the only sensor that measures the coefficient. Suppose instead that several sensors measure it. A tree rooted at one of them preserves short routes from that sensor, but the data of the others must first travel toward the root and then back out. Could a sensor that measures none of this coefficient be a better root? In this section, we determine how long the iteration takes on a given rooted tree and use the result to choose the root.

\subsection{Settling Time and the Choice of Root}

Fix one coefficient in the separable problem of Proposition~\ref{prop:separation} and suppress its index. Let \(\Scal=\{i:h_i>0\}\ne\varnothing\) be the set of measuring sensors, so that \(g_i=h_i+\alpha/N>0\), \(c_i=0\) outside \(\Scal\), and every sensor must recover \(\widehat\xi=\sum_{j\in\Scal}c_j/\sum_{i\in\Vcal}g_i\).

Fix a spanning tree \(\Tcal\) and a root \(o\in\Vcal\). As in Section~\ref{sec:primitives}, orient the tree away from \(o\) and use the penalties of Definition~\ref{def:subtree} at \(\theta=1\), now with \(\omega=2\) and zero initialization. Write \(d_i=\dist_{\Tcal}(o,i)\) and \(S(q)=\sum_{i\in\sub(q)}g_i\), so that \(S(o)\) is the total curvature. To recover the sum for arbitrary measurement values, a sensor must receive information from every measuring sensor. We therefore study the \emph{uniform settling time} \(\Ksettle(\Tcal,o,\Scal)\), the smallest \(K\) such that \(\xi_q^k=\widehat\xi\) for all sensors \(q\), all \(k\ge K\), and every data vector supported on \(\Scal\). In contrast, \(K_\epsilon\) in Problem~\ref{prob:main} records the first iteration that meets a tolerance for a given data vector. A \emph{root branch} is the subtree of one child of \(o\). If a root branch has curvature exactly \(S(o)/2\), denote its vertex set by \(B\); otherwise set \(B=\varnothing\). Since \(g_o>0\), at most one such branch exists.

For the choice of the root, define for each \(o\in\Vcal\) the largest distance over which data are collected plus the largest distance over which the result is distributed, and compare it with the largest distance that any one contribution must travel regardless of the root:
\begin{equation}
  \Phi(o)=\underbrace{\max_{j\in\Scal}\dist_{\Gphys}(o,j)}_{\text{collection}}+\underbrace{\max_{q\in\Vcal}\dist_{\Gphys}(o,q)}_{\text{distribution}},\qquad
  L=\max_{j\in\Scal,\,q\in\Vcal}\dist_{\Gphys}(j,q).
  \label{eq:phi}
\end{equation}

\begin{figure}[t]
\centering
\newcommand{\band}[2]{\includegraphics[width=0.8\linewidth,trim=0 #1 0 #2,clip]{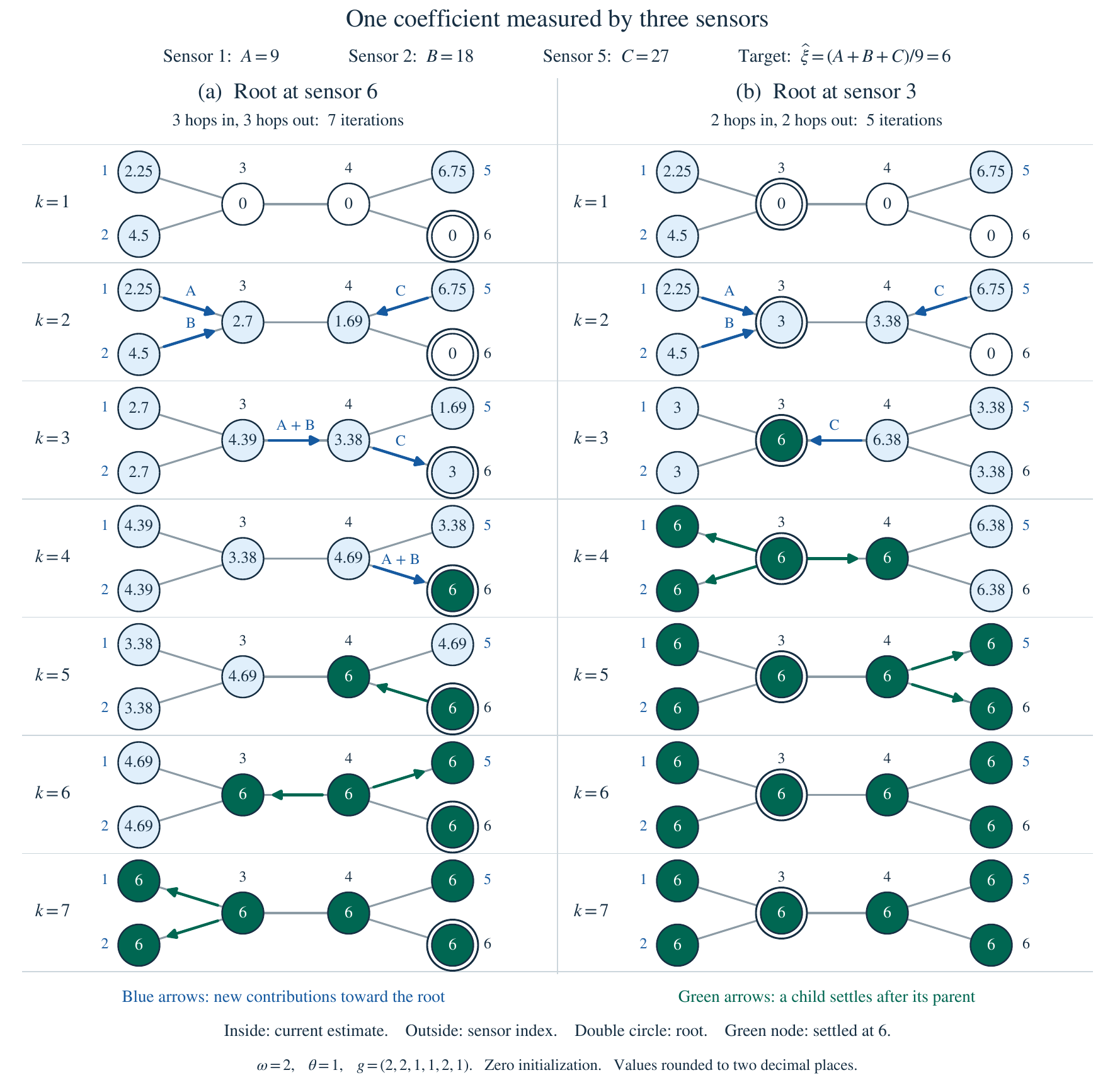}\par\nointerlineskip}
\band{720.6}{58}
\band{631.6}{111}
\band{452.6}{290}
\band{272.6}{470}
\band{93.6}{649}
\caption{Effect of the root on the same five links, shown at iterations 1, 3, 5, and 7. Sensors 1, 2, and 5 contribute \(A=9\), \(B=18\), and \(C=27\), with \(g=(2,2,1,1,2,1)\), \(\theta=1\), and \(\omega=2\), so the target is \((A+B+C)/9=6\). Numbers inside the nodes are current estimates, rounded to two decimal places; numbers outside give the sensor index. Double circles mark the root, and green nodes hold the target value. Blue arrows trace new contributions to the root sum, and green arrows mark a child that settles after its parent.}
\label{fig:overlap_roots}
\end{figure}

Fig.~\ref{fig:overlap_roots} compares two roots on the same six-sensor tree when sensors 1, 2, and 5 measure the coefficient. Here \(S(o)=9\), every subtree has integer curvature, and so \(B=\varnothing\). With root 6, the data travel up to three hops in and three hops out, and the network settles at iteration seven. With root 3, it settles at iteration five. Neither root measures the coefficient. Taking this tree as the physical network, \(L=3\), sensors 3 and 4 both minimize \(\Phi\), and the resulting five iterations are within one of the lower bound of four.

The following theorem makes this precise. By part (a), the settling time is one more than the longest trip of a contribution to the root and out again, with a correction of two iterations when a root branch carries half the curvature. By part (b), no design can settle in fewer than \(1+L\) iterations. By part (c), the root that minimizes \(\Phi\) is within a factor of two of this bound. This rule minimizes an upper bound on the settling time and need not minimize the exact value when the correction applies.

\begin{theorem}
\label{thm:settle}
Under the assumptions above, the following hold.
\begin{enumerate}[label=(\alph*),leftmargin=2em]
  \item On any spanning tree \(\Tcal\) rooted at any \(o\in\Vcal\),
  \begin{equation}
    \Ksettle(\Tcal,o,\Scal)=1+\max_{j\in\Scal,\,q\in\Vcal}\bigl(d_j+d_q-2\,\one_{\{j\in B,\,q\in B\}}\bigr)\ \le\ 1+\max_{j\in\Scal}d_j+\ecc_{\Tcal}(o),
    \label{eq:settle}
  \end{equation}
  where \(\ecc_{\Tcal}(o)=\max_qd_q\), with equality when \(B=\varnothing\).
  \item Every design with connected support, positive penalties, and \(0<\omega\le2\), chosen independently of the data values, requires at least \(1+L\) iterations for exact recovery at every sensor for all data supported on \(\Scal\).
  \item Let \(\Tcal_o\) be a breadth-first tree of \(\Gphys\) rooted at \(o\), and let \(o^\star\in\argmin_{o\in\Vcal}\Phi(o)\). Then \(1+\Phi(o^\star)\) is the smallest value of the bound in~\eqref{eq:settle} over all rooted spanning trees, and
  \begin{equation}
    1+L\ \le\ \Ksettle(\Tcal_{o^\star},o^\star,\Scal)\ \le\ 1+\Phi(o^\star)\ \le\ 1+2L.
    \label{eq:factor}
  \end{equation}
\end{enumerate}
\end{theorem}

The proof is given in Appendix~\ref{app:settle_proof}.

\subsection{Use in the Construction}
\label{sec:rootuse}

The construction in Section~\ref{sec:construction} applies Theorem~\ref{thm:settle}(c) to groups of coefficients with the same exact measuring set. The rule uses only the physical distances and the measuring set. It minimizes a bound on the uniform settling time, and not the number of iterations needed to reach a prescribed tolerance. Across the cyclic networks of Table~\ref{tab:diam} with randomly placed informative supports of size one to four, the worst-case settling ratio \((1+\Phi(o^\star))/(1+L)\) averages 1.07 on the \(4\times4\) grid, 1.18 on the small-world network, and 1.28--1.30 on the ring topologies.

For one source \(s\), the triangle inequality gives \(\Phi(o)\ge\ecc_{\Gphys}(s)=\Phi(s)\), which recovers the owner as a valid root. At the other extreme, if every sensor has even a weak response to every coefficient, then \(\Scal_r=\Vcal\) and \(\Phi(o)=2\ecc_{\Gphys}(o)\) for all coefficients. Exact supports alone then cannot distinguish where the information is concentrated, and the magnitudes of the sensing profiles must enter the choice of the root. This is the case for the general sensing operators considered next.
\section{Tree Construction for General Sensing Operators}
\label{sec:construction}

The root rule of Section~\ref{sec:several} treats the weakest response as seriously as the strongest. This is appropriate for exact recovery of every data vector. It also means that two coefficients measured most strongly at opposite ends of the network can receive the same tree. In this section, we consider sensing operators that couple the coordinates, for which most sensors respond to most coordinates, and use the magnitude of the responses to choose the routes. The magnitudes serve only this purpose. The node solves of ADMM retain the full matrices \(\widetilde H_i\), including all interactions between coordinates. Section~\ref{sec:extension} describes the choice of the trees and of the basis, and Section~\ref{sec:algorithm} gives the algorithm and its cost.

\subsection{From Sensing Profiles to Trees}
\label{sec:extension}

\textbf{Sensing profiles:}
For a candidate basis \(U\in\mathcal U=\{I_n,F^*\}\), the profile of coordinate \(r\) is the vector \((h_{1,r},\dots,h_{N,r})\) of the curvatures in~\eqref{eq:profile}. The entry \(h_{i,r}\) is the squared response of sensor \(i\) to a unit change in coordinate \(r\), scaled by the noise variance. It is known before any data are acquired and can be computed without assembling a dense information matrix. Write \(\hat g_i=Fg_i\). We index pixels and frequencies on the \(n_x\times n_y\) grid (\(n=n_xn_y\)) by \(p=(p_1,p_2)\) and \(k=(k_1,k_2)\), take differences modulo the grid, and let
\[
  \psi_i(p)=\frac1n\sum_{k\in\Omega_i}\exp\bigl(2\pi\mathrm i[k_1p_1/n_x+k_2p_2/n_y]\bigr)
\]
denote the point spread function of \(\Omega_i\).

The following lemma gives the profiles in the two bases. The pixel profile scales the local gain intensity by the sampling fraction and the inverse noise variance. The Fourier profile sums the power spectrum of the gain, shifted by the coordinate, over the sampled frequencies. The two can differ considerably. Suppose, for example, that the masks and noise variances of all sensors coincide and that the gains are translations \(g_i(p)=g(p-a_i)\). A translation changes only the phase of \(\hat g_i\), so the Fourier profiles cannot distinguish the sensors, whereas the pixel profiles distinguish them wherever the gain magnitudes differ. Parallel imaging is close to this case.

\begin{lemma}
\label{lem:profiles}
For every sensor \(i\in\Vcal\), the entries of the information matrix and its diagonal in pixel (\(U=I_n\)) and Fourier (\(U=F^*\)) coordinates are
\begin{align}
  (H_i)_{p,q}&=\sigma_i^{-2}\,\overline{g_i(p)}\,g_i(q)\,\psi_i(p-q),
  &h^{\mathrm{pix}}_{i,p}&=\frac{|\Omega_i|}{n\sigma_i^2}|g_i(p)|^2,\label{eq:pix_profile}\\
  (FH_iF^*)_{r,s}&=\frac1{n\sigma_i^2}\sum_{k\in\Omega_i}\overline{\hat g_i(k-r)}\,\hat g_i(k-s),
  &h^{\mathrm{Fou}}_{i,r}&=\frac1{n\sigma_i^2}\sum_{k\in\Omega_i}|\hat g_i(k-r)|^2.\label{eq:fou_profile}
\end{align}
\end{lemma}

The proof is given in Appendix~\ref{app:profiles}.

\textbf{Selection of the sensors used for routing:}
In a separating basis we use the exact measuring sets \(\Scal_r\). Otherwise, sidelobes and partial apertures can make \(h_{i,r}>0\) at every sensor, and we retain only the strongest responses. For \(0<t\le1\), let
\begin{equation}
 \Ical_r(t)=
 \begin{cases}
 \Scal_r, &\text{in a separating basis},\\
 \{i:h_{i,r}\ge t\max_jh_{j,r}\}, &\text{in a coupled basis, if }\max_jh_{j,r}>0,\\
 \varnothing, &\text{otherwise}.
 \end{cases}
 \label{eq:informative}
\end{equation}
Coordinates with identical sets form a group \(\mathcal C\) with common set \(\Ical_{\mathcal C}\) and share one tree. This tree spans all sensors, including those below the threshold, and no measurement is discarded. For example, the coupled profile \((1,0.01,0)\) at \(t=0.1\) selects sensor 1 alone for routing, but sensor 2 still contributes to the reconstruction, and the results for a single measuring sensor in Section~\ref{sec:theory_bounds} do not apply.

\begin{figure}[t]
\centering
\newcommand{\bandrc}[2]{\includegraphics[width=.76\linewidth,trim=0 #1 0 #2,clip]{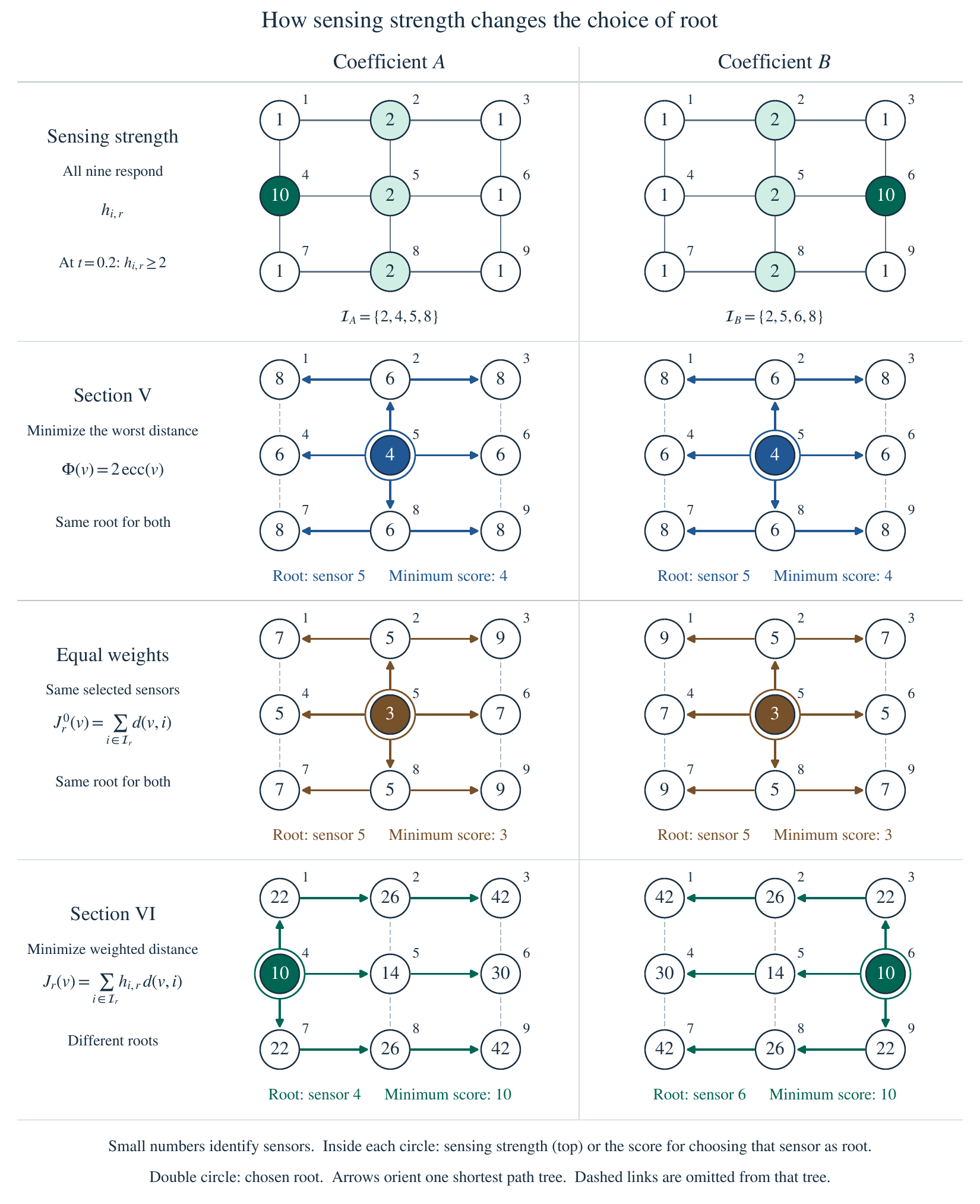}\par\nointerlineskip}
\bandrc{697.5}{35}
\bandrc{488.5}{277}
\bandrc{69}{696}
\caption{Root selection on a \(3\times3\) grid. Top: sensing strengths, with the sensors selected at \(t=0.2\) shaded. Middle and bottom: value of \(\Phi\) and of the weighted distance in~\eqref{eq:centre} at every candidate root, with the minimizer circled twice. Scores are comparable within a row. A smaller weighted distance does not by itself imply fewer ADMM iterations.}
\label{fig:root_comparison}
\end{figure}

\textbf{Weighted graph median:}
If every sensor responds to coordinate \(r\), then \(\Scal_r=\Vcal\) and the score of Section~\ref{sec:several} is \(\Phi(v)=2\ecc_{\Gphys}(v)\), which depends only on the physical network. Fig.~\ref{fig:root_comparison} shows two such coefficients on a \(3\times3\) grid. Sensor 4 responds most strongly to coefficient \(A\) and sensor 6 to coefficient \(B\), but the physical center, sensor 5, minimizes \(\Phi\) for both. At \(t=0.2\), the selected sets are \(\{2,4,5,8\}\) and \(\{2,5,6,8\}\). Minimizing the unweighted sum of distances to either set still gives sensor 5. We therefore weight each distance by the response of the sensor to which it leads. For \(A\), moving the root from sensor 5 to sensor 4 saves one hop of weight 10 and adds one hop to each of three sensors of weight 2, so the score falls from 14 to 10. For \(B\), sensor 6 is selected in the same way.

\textbf{Choice of the root and the penalties: }
The tree of a group is a breadth-first tree \(\Tcal_{\mathcal C}\) of \(\Gphys\) rooted at a sensor \(c_{\mathcal C}\). If \(\Ical_{\mathcal C}\) is empty, \(c_{\mathcal C}\) is a physical center. If \(\Ical_{\mathcal C}\) contains one sensor, \(c_{\mathcal C}\) is that sensor; with exclusive ownership in a separating basis, this gives the trees of Section~\ref{sec:theory_bounds}. If several sensors measure the group in a separating basis and \(\theta=1\), \(\omega=2\), we take \(c_{\mathcal C}=o^\star\) from Theorem~\ref{thm:settle}(c). In all other cases, we use the weighted median
\begin{equation}
  c_{\mathcal C}\in\argmin_{v\in\Vcal}\sum_{i\in\Ical_{\mathcal C}}h_{i,r_{\mathcal C}}\dist_{\Gphys}(v,i),
  \label{eq:centre}
\end{equation}
where \(r_{\mathcal C}\) is the first coordinate of the group in a fixed ordering. The score is minimized for this representative; other members of the group may have different strengths even though their selected sets coincide. The weighted median is a heuristic, and the guarantee of Theorem~\ref{thm:settle} does not extend to it. We also tested growing a separate tree from each selected sensor and joining the pieces, which cost up to twice as much in our experiments. A common ordering of the sensors is used to break ties and to visit neighbors in the breadth-first search, so that every sensor builds the same trees. For each coordinate \(r\in\mathcal C\), we set \(\Ecal_r=\Tcal_{\mathcal C}\) and use the penalties of Definition~\ref{def:subtree} with \(g_{i,r}=h_{i,r}+\alpha/N\), where all sensors contribute their curvatures. Coordinates can thus share a tree without sharing penalties.

\textbf{Choice of the basis:}
The previous steps give one design for each candidate basis, all with the same number of transmitted scalars per iteration. In a coupled basis the iteration count is not known in closed form, and the profiles do not describe the interactions in the node solves. We therefore compare the designs before acquisition on a synthetic image, the probe
\begin{equation}
  x^{\mathrm p}=F^*(\gamma\odot Fw),\qquad \gamma_k=\exp\bigl(-\|\nu_k\|_2^2/0.15^2\bigr),
  \label{eq:probe}
\end{equation}
where \(w\sim\mathcal N_{\C}(0,I_n)\) is drawn once with a fixed seed and \(\nu_k\in[-\frac12,\frac12)^2\) is the spatial frequency of index \(k\) in cycles per pixel. The noiseless probe data are \(b_i^{\mathrm p}=H_ix^{\mathrm p}\), and the centralized solution is \(\widehat x^{\mathrm p}=(\sum_iH_i+\alpha I_n)^{-1}\sum_ib_i^{\mathrm p}\). For each \(U\), we run the updates of Section~\ref{sec:coords} from zero with \(\theta=1\). Let \(K^{\mathrm p}(U)\) be the first iteration that meets the target tolerance against \(\widehat x^{\mathrm p}\), or \(\infty\) if there is none within \(K_{\max}=300\) iterations. We select
\begin{equation}
  U^\star\in\argmin_{U\in\mathcal U}K^{\mathrm p}(U)
  \label{eq:trialrun}
\end{equation}
and prefer pixels in case of a tie. A tie at \(\infty\) means that neither run met the tolerance. Since a different scene can excite different coordinates, the ranking is empirical. Section~\ref{sec:exp_radar_map} compares it with the ranking on the test scenes.

\subsection{Algorithm and Design Cost}
\label{sec:algorithm}

The construction is summarized in Algorithm~\ref{alg:spt}. Lines~\ref{ln:dist}--\ref{ln:basis} use only public metadata: the network, the operators, the noise variances, the sensor ordering, and the seed of the probe. If every sensor holds these, it can compute the same design locally and no communication is needed. The profiles are not used in the reconstruction in line~\ref{ln:solve}, since replacing the full matrices by their diagonals would change the problem that is solved.

\begin{algorithm}[t]
\caption{Construction of \(\SPT\) and reconstruction}
\label{alg:spt}
\begin{algorithmic}[1]
\Require network \(\Gphys\), masks, gains, noise variances, \(\alpha\), prescribed basis or candidate set \(\mathcal U\), threshold \(t\), scale \(\theta\), relaxation \(\omega\), tolerance \(\epsilon\)
\Ensure basis, tree and penalties for every coordinate, and local reconstructions
\State Compute all physical distances and eccentricities by breadth-first search \label{ln:dist}
\For{each candidate basis \(U\)}
  \State Compute \(h_{i,r}\) by Lemma~\ref{lem:profiles} and set \(g_{i,r}\gets h_{i,r}+\alpha/N\) \label{ln:profile}
  \State Group the coordinates by the sets \(\Ical_r(t)\) in~\eqref{eq:informative} \label{ln:group}
  \For{each group \(\mathcal C\)}
    \If{\(\Ical_{\mathcal C}=\varnothing\)} \label{ln:root}
      \State \(c_{\mathcal C}\gets\) physical center
    \ElsIf{\(\Ical_{\mathcal C}=\{s\}\)}
      \State \(c_{\mathcal C}\gets s\)
    \ElsIf{\(U\) is separating, \(\theta=1\), and \(\omega=2\)}
      \State \(c_{\mathcal C}\gets o^\star\) of Theorem~\ref{thm:settle}(c)
    \Else
      \State \(c_{\mathcal C}\gets\) weighted median~\eqref{eq:centre}
    \EndIf
    \State \(\Tcal_{\mathcal C}\gets\) breadth-first tree of \(\Gphys\) rooted at \(c_{\mathcal C}\) \label{ln:tree}
    \State For each \(r\in\mathcal C\), set \(\Ecal_r\gets\Tcal_{\mathcal C}\) and \(\tau_{(p,q),r}\gets\theta S_r(q)\) from the leaves to the root \label{ln:pen}
  \EndFor
  \State \textbf{if} coupled bases are compared \textbf{then} compute \(K^{\mathrm p}(U)\) with the probe~\eqref{eq:probe} at \(\theta=1\) \label{ln:probe}
\EndFor
\State Keep the prescribed basis, or select \(U^\star\) by~\eqref{eq:trialrun} \label{ln:basis}
\State After acquisition, run~\eqref{eq:node_update_general} and~\eqref{eq:relaxed} from zero with the full \(\widetilde H_i\) and ridge term \((\alpha/N)I_n\) \label{ln:solve}
\end{algorithmic}
\end{algorithm}

Some iteration counts can be computed without a probe. In a separating basis with \(\theta=1\) and exclusive ownership, Corollary~\ref{cor:hitting} gives the number of iterations to a tolerance for \(\omega\in\{1,2\}\). Before acquisition, we include all potential owners, which gives an upper bound if some coefficients vanish. When several sensors measure a coefficient and \(\omega=2\), Theorem~\ref{thm:settle} gives the uniform settling time instead. These counts and the probe counts answer different questions, and we do not compare them with each other to select a basis. For coupled operators, neither the convergence of the iteration at \(\omega=2\) nor its speed is guaranteed. The design does, however, preserve the solution, as stated next.

\begin{remark}
\label{rem:fixed}
In any basis and for any trees and positive penalties, the primal image at a fixed point of the iteration equals the centralized estimator~\eqref{eq:central}.
\end{remark}

The proof is given in Appendix~\ref{app:fixed}.

Finally, we bound the cost of the design. Constructing the trees and penalties takes polynomial time and requires no simulated ADMM iteration; only the comparison of bases does. An alternative would be to search over supports. Their number is exponential in the network size, and the penalties of each candidate have to be optimized before it can be judged. On the 16-sensor small-world network of Section~\ref{sec:exp_strong}, this took between \(2\times10^4\) and \(3\times10^4\) simulated iterations per candidate, whereas the selection of the basis took 103 (Table~\ref{tab:effort}\insupp{}).

\begin{proposition}
\label{prop:complexity}
Let \(G\le n\) be the number of groups for a basis and \(s=\max\{1,\max_r|\Ical_r(t)|\}\).
\begin{enumerate}[label=(\alph*),leftmargin=2em]
  \item The distances in line~\ref{ln:dist} cost \(O(N(N+|\Ephys|))\) once. For each candidate basis, lines~\ref{ln:profile}--\ref{ln:pen} cost
  \begin{equation}
    O\bigl(Nn\log n+G(Ns+|\Ephys|)+nN\bigr)
    \label{eq:complexity}
  \end{equation}
  operations in Fourier coordinates, and the same without the factor \(\log n\) in pixel coordinates. The memory is \(O(Nn+GN+N^2)\).
  \item In a separating basis with \(\theta=1\), the uniform settling time at \(\omega=2\) costs \(O(N)\) per coordinate. Under exclusive ownership and \(\omega=1\), the count~\eqref{eq:spt_hitting} costs \(O(N^2K_\epsilon)\) in total. With dense operators and \(m_U=\min\{K^{\mathrm p}(U),K_{\max}\}\), the probe runs in line~\ref{ln:probe} cost
  \[
    O\Bigl(|\mathcal U|Nn^3+\sum_{U\in\mathcal U}m_UNn^2\Bigr).
  \]
\end{enumerate}
\end{proposition}

The proof is given in Appendix~\ref{app:complexity}.

\section{Numerical Evaluation}
\label{sec:experiments}

In this section, we evaluate the communication of \(\SPT\) when the assumptions of Section~\ref{sec:theory_bounds} are relaxed. We start with separable problems, where we use plain ADMM and allow freely optimized penalties. We then consider coupled radar operators with one tuned penalty scale and with penalties tuned for every edge and coordinate, and vary the relaxation and the network size. Finally, we compare with methods outside full-copy consensus.

\subsection{Baselines and Protocol}
\label{sec:protocol}

We compare \(\SPT\) with four baselines that use a common graph, each on the best shared support found by a search over candidates:
\begin{enumerate}[label=(\roman*),leftmargin=2.4em]
  \item standard practice, with one scalar penalty shared across all edges and coordinates, tuned on the executed trajectory~\cite{ghadimi2015optimal};
  \item the same rule, that is, the subtree curvature rule of Definition~\ref{def:subtree} on the best common spanning tree with one tuned scale \(\theta\), which isolates the effect of topology;
  \item per-edge optimization, with one optimized penalty per physical link shared across all coordinates~\cite{ma2019tight};
  \item the strongest baseline, with penalties optimized independently for every active edge and every coordinate.
\end{enumerate}
In every comparison, \(\SPT\) receives the same tuning as its counterpart: one tuned scale \(\theta\) against (i) and (ii), and independent optimization for every edge and coordinate against (iv). Candidate common supports are breadth-first trees rooted at every node and random spanning trees, ranked by total hop distance from the informative sensors, together with the full graph \(\Gphys\). In separable regimes we also include ranked trees augmented with one or two edges.

Every reported iteration count is attained by an explicit penalty vector. When penalties vary across coordinates, a common design depends on the basis \(U\); unless noted otherwise, common baselines are optimized in the basis selected for \(\SPT\). We report cost per coordinate as \(\Bcal_\epsilon/(4n)\), that is, active edges per coefficient times iterations. All experiments use plain ADMM, \(\omega=1\), except in Section~\ref{sec:exp_relaxed}. \suppsec{sup:protocol} describes the penalty optimizer and its convergence checks.

\subsection{Separable Sensing}
\label{sec:exp_exact}

We first consider uniform illumination and Fourier coordinates, for which Proposition~\ref{prop:separation} holds. The sensing contrast is \(\chi=\kappa/a=10\), where \(a=\alpha/N\) is the local ridge weight. Under exclusive ownership, \(h_{i,r}=\kappa\one_{\{i=s(r)\}}\) and every node owns at least one coordinate. Under neighborhood ownership, the physical neighbors of the owner also hold weaker measurements, \(h_{i,r}=\kappa/4\). We use \(5\times5\) and \(6\times6\) grids and a random geometric graph with \(N=25\). At \(\epsilon=10^{-2}\), \(\SPT\) reduces communication by 4\% to 12\% relative to the strongest baseline in all six network and sensing configurations. At \(\epsilon=10^{-3}\), it is cheaper in five and ties in the sixth. At \(\epsilon=10^{-4}\), common supports with freely optimized penalties become 2.5\% to 12.5\% cheaper (Table~\ref{tab:sweep}\insupp{}). This crossover is outside the scope of Proposition~\ref{thm:dominance}, which compares trees with the same penalty rule, as noted in Section~\ref{sec:dominance}.

The choice of tree is close to the best available. An oracle that selects the best tree among six candidates per coordinate, with equal optimization effort, matches \(\SPT\) at \(\epsilon=10^{-2}\) on all tested grids (\(5\times5\) through \(8\times8\)) and differs by at most one to three iterations at finer tolerances. On a \(3\times3\) grid, enumeration of all 431 connected subgraphs confirms that \(\SPT\) (104 transmissions per coefficient) outperforms the best cost found by numerical penalty tuning over all common supports (112) at \(\epsilon=10^{-2}\).

Relative to standard scalar-tuned ADMM the savings are larger, but on regular grids they come mainly from the penalty rule. On the \(5\times5\) grid under exclusive ownership at \(\epsilon=10^{-2}\), \(\SPT\) requires 600 transmissions per coefficient, against 1416 for a tuned scalar penalty and 624 for the same rule on a common tree. These observations persist under other regularizers. Adding a quadratic smoothness penalty, which preserves the decomposition in the Fourier basis, left the iteration counts unchanged. With isotropic total variation, which couples the coefficients, the constructed trees on a \(3\times3\) grid needed 0\% to 11\% fewer iterations than the best of all 192 common spanning trees (\suppsec{sup:tv}).

\subsection{Distributed Radar with Realistic Beams}
\label{sec:exp_radar_map}

We next simulate a distributed radar in which the beams couple the coordinates. A circular array of \(N=16\) sensors at radius 1.5 observes a \(16\times16\) phantom on \([-1,1]^2\). Each sensor \(i\) is aimed at the scene center, samples spatial frequencies within an angular wedge of width \(w_\Omega\) around its look direction (including the zero frequency), and illuminates the scene through a directional beam pattern \(g_i(p)=\sinc(\vartheta_i(p)/w_g)\) that retains physical sidelobes. Here \(\vartheta_i(p)\) is the off-boresight angle to pixel \(p\), and \(w_g=\infty\) denotes uniform illumination. Varying \(w_\Omega\in\{22.5^\circ,45^\circ,90^\circ,180^\circ,360^\circ\}\) and \(w_g\in\{\text{uniform},40^\circ,20^\circ,10^\circ,5^\circ\}\) gives a 25-point grid between two separable limits: uniform beams are diagonal in Fourier coordinates, and a complete frequency aperture is diagonal in pixels. We set measurement precision \(\kappa=200\), ridge parameter \(a=1\), and threshold \(t=0.1\), and evaluate all 25 configurations on a 4-regular ring lattice, a Watts--Strogatz small-world graph, a \(4\times4\) grid, and a random geometric graph, at \(\epsilon\in\{10^{-2},10^{-3}\}\) over three independent noise realizations.

The probe~\eqref{eq:trialrun} reliably selects Fourier coordinates for uniform beams with partial apertures and pixel coordinates for directional beams. Across the 100 configurations of the first realization, it selects the cheaper routing basis in 97 cases at \(\epsilon=10^{-2}\) and 91 cases at \(\epsilon=10^{-3}\). Its mean overhead relative to an oracle basis choice is 0.2\% and 0.6\%. Static spectral indicators alone make 77 and 84 correct selections.

\begin{figure}[t]
\centering
\includegraphics[width=0.95\linewidth]{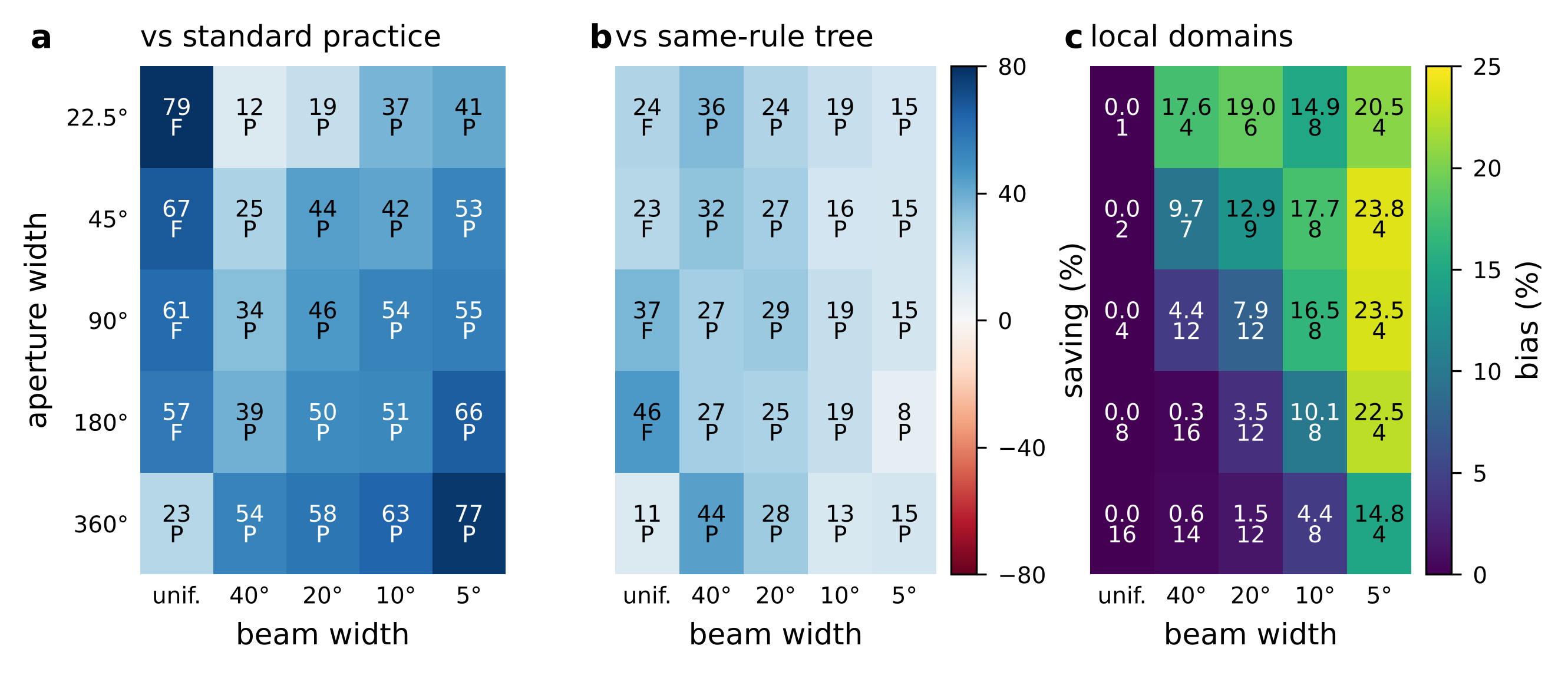}
\caption{Communication savings across the distributed radar beam and aperture parameters at \(\epsilon=10^{-2}\) with one tuned penalty scale per design, averaged over four network topologies. (a) Percentage saving of \(\SPT\) relative to standard scalar-tuned ADMM and (b) relative to the subtree curvature rule on the best common tree, annotated with the basis selected by the probe run (F: Fourier, P: pixel). (c) Partial consensus baseline: relative reconstruction error when truncating local sensor domains at 1\% of peak sensitivity (top) and mean active sensors per coordinate (bottom).}
\label{fig:radar_map}
\end{figure}

Fig.~\ref{fig:radar_map} shows the savings across the aperture and beam grid. Across all 300 configurations, \(\SPT\) reduces communication by 48\%--49\% on average at \(\epsilon=10^{-2}\) and 54\%--55\% at \(\epsilon=10^{-3}\) relative to standard scalar-tuned ADMM, with no losses. Against the same rule on the best common tree, which isolates the effect of topology, the average savings are 20\%--24\%, with wins in 583 of 600 comparisons. The 17 losses occur primarily on the low-diameter random geometric graph under narrow beams. Savings peak when sensor information is strongly localized in either frequency (uniform beams, narrow apertures) or space (narrow beams), and diminish when wide beams and narrow apertures spread every sensor's sensitivity across the scene.

\subsection{Independently Tuned Penalties}
\label{sec:exp_strong}

In the next experiment, every design may optimize a separate penalty for every active edge and every coordinate. Table~\ref{tab:radar_map_strong} reports twelve representative configurations on all four networks. The results depend on the network. On the ring lattice and the small-world graph, \(\SPT\) never loses. It saves 21\% to 44\% with uniform beams, 0.4\% to 18\% with realistic beams and partial apertures, and up to 10\% with the full aperture, for mean savings of 17\% and 13\%. On the grid and the random geometric graph, the mean savings are 4.5\% and 3.3\%, with six losses of 2\% to 17\% and four ties among the 24 configurations.

\begin{table*}[t]
\centering
\caption{Comparison with the Strongest Common-Graph Baseline}
\label{tab:radar_map_strong}
\footnotesize
\setlength{\tabcolsep}{4pt}
\begin{tabular}{rrcrrrrrrrr}
\toprule
& & & \multicolumn{2}{c}{ring lattice} & \multicolumn{2}{c}{small world} & \multicolumn{2}{c}{\(4\times4\) grid} & \multicolumn{2}{c}{random geometric}\\
\cmidrule(lr){4-5}\cmidrule(lr){6-7}\cmidrule(lr){8-9}\cmidrule(lr){10-11}
aperture & beam & basis & \(\SPT\) & saving & \(\SPT\) & saving & \(\SPT\) & saving & \(\SPT\) & saving\\
\midrule
\(22.5^\circ\) & unif. & F & 135 & 43.8\,T & 135 & 25.0\,T & 180 & 7.7\,T & 120 & 11.1\,T\\
\(90^\circ\) & unif. & F & 180 & 36.8\,T & 165 & 21.4\,T & 210 & 30.0\,T & 165 & 0.0\,T\\
\(180^\circ\) & unif. & F & 180 & 36.8\,T & 180 & 25.0\,T & 240 & 15.8\,T & 165 & 21.4\,T\\
\(22.5^\circ\) & \(40^\circ\) & P & 765 & 0.4\,G & 645 & 12.4\,G & 705 & \(-8.8\)\,G & 615 & 6.8\,T\\
\(90^\circ\) & \(40^\circ\) & P & 525 & 8.9\,G & 450 & 9.1\,T & 465 & \(-2.0\)\,G & 360 & 11.1\,T\\
\(180^\circ\) & \(40^\circ\) & P & 390 & 7.1\,T & 330 & 8.3\,T & 345 & 4.2\,G & 270 & 10.0\,T\\
\(22.5^\circ\) & \(5^\circ\) & P & 495 & 8.3\,T & 390 & 10.3\,T & 420 & 3.4\,T & 360 & 0.0\,T\\
\(90^\circ\) & \(5^\circ\) & P & 465 & 11.4\,T & 360 & 14.3\,T & 405 & 6.9\,T & 330 & 4.3\,T\\
\(180^\circ\) & \(5^\circ\) & P & 390 & 13.3\,T & 315 & 12.5\,T & 330 & 8.3\,T & 270 & 0.0\,T\\
\(180^\circ\) & \(10^\circ\) & P & 420 & 17.6\,T & 330 & 15.4\,T & 375 & 7.4\,T & 285 & 0.0\,T\\
\(360^\circ\) & \(5^\circ\) & P & 270 & 10.0\,T & 225 & 0.0\,T & 270 & \(-12.5\)\,T & 210 & \(-16.7\)\,T\\
\(360^\circ\) & \(10^\circ\) & P & 255 & 10.5\,T & 210 & 0.0\,T & 255 & \(-6.2\)\,T & 180 & \(-9.1\)\,T\\
\midrule
\multicolumn{3}{l}{mean saving} & \multicolumn{2}{r}{17.1} & \multicolumn{2}{r}{12.8} & \multicolumn{2}{r}{4.5} & \multicolumn{2}{r}{3.3}\\
\multicolumn{3}{l}{losses, ties} & \multicolumn{2}{r}{0, 0} & \multicolumn{2}{r}{0, 2} & \multicolumn{2}{r}{4, 0} & \multicolumn{2}{r}{2, 4}\\
\bottomrule
\end{tabular}
\tabnote{For each network, the first column is the cost of \(\SPT\) (edges per coefficient times iterations) and the second is the percentage saving over the cheapest common design. Penalties are optimized independently for every edge and coordinate in the basis selected by the probe (F: Fourier, P: pixel). Letters indicate the cheapest common support: best searched common tree (T) or full physical graph (G).}
\end{table*} 

The losses are of two kinds. With \(40^\circ\) beams and narrow apertures, the full grid wins. The grid has only 24 links against 15 for a tree, so using every link costs 1.6 times as much per iteration as a tree, against 2.1 times on the ring lattice and the small-world graph, and independently tuned penalties on the full grid need far fewer iterations (27 against 47 at the \(22.5^\circ\) aperture). With the full aperture, a single common tree with optimized penalties finishes one or two iterations earlier on the grid and the random geometric graph. Every sensor then observes every frequency, so there is little to gain from the placement of the trees. The random geometric graph also has the smallest diameter of the four, three hops, which leaves the least propagation distance to save. In this coupled regime the sets~\eqref{eq:informative} are not exact supports, so Lemma~\ref{lem:propagation} does not predict an advantage, and the numbers compare the best designs found by the search.

Optimizing the common designs only in the basis chosen for \(\SPT\) could favor \(\SPT\). At the twelve points on the small-world graph, we therefore optimized both common trees and the full graph again in the other basis, which lowered the best common cost at two points. Against the best common design in either basis, \(\SPT\) costs less at nine points, the same at two, and more at one: with the \(22.5^\circ\) aperture and \(40^\circ\) beams, a common tree optimized in Fourier coordinates costs 570 against 645 for \(\SPT\) in pixel coordinates, 12\% less. We ran this check on one network only, so Table~\ref{tab:radar_map_strong} reports common designs in the evaluated basis.

\subsection{Over-Relaxed Iterations}
\label{sec:exp_relaxed}

The optimal design of Theorem~\ref{thm:optimal} uses \(\omega=2\), while the previous comparisons use plain ADMM. We now consider the effect of over-relaxation on both sides of the comparison for coupled operators. On the twelve small-world configurations at unit penalty scale, selecting \(\omega\in\{1.5,1.9,2\}\) reduces the iteration counts of \(\SPT\) by 25\%--60\% (45\% on average) relative to plain ADMM. The value \(\omega=2\) performs best in nine cases and \(\omega=1.5\) in two wide-beam cases.

We then repeat the comparison of Section~\ref{sec:exp_strong} on the small-world network. For each design, we screen \(\omega\in\{1,1.5,1.9,2\}\) before optimizing its penalties. Relaxation reduces the cost of the constructed trees by 27\% to 50\% and that of the best common design by 30\% to 56\%, so it favors neither side. With relaxation on both sides, the constructed trees cost less than every common design at nine points, the same at one, and more at two, for a mean saving of 8\%, against 13\% at the same points with plain ADMM (Table~\ref{tab:relaxed}\insupp{}). Both losses occur with the full aperture, where a common tree finishes in seven iterations against eight. With uniform beams, where the problem is nearly separable, the constructed trees need five or six iterations and the best common trees seven. Those common trees have diameter six, whereas the best possible common tree on this network has diameter five (Table~\ref{tab:diam}).

\subsection{Scaling with Network Size}
\label{sec:exp_nsweep}

Theorem~\ref{thm:optimal} ties the advantage to the diameter, which grows with the network. We therefore evaluate \(N\in\{9,16,25,36\}\) sensors arranged around the scene, for four representative radar configurations. The ring lattice and small-world networks maintain degree four, the grid scales as \(\sqrt N\times\sqrt N\), and the radius of the random geometric graph scales as \(N^{-1/2}\) to preserve constant mean degree. The network diameters grow from 2--4 hops at \(N=9\) to 5--10 hops at \(N=36\).

\begin{figure}[t]
\centering
\includegraphics[width=0.86\linewidth]{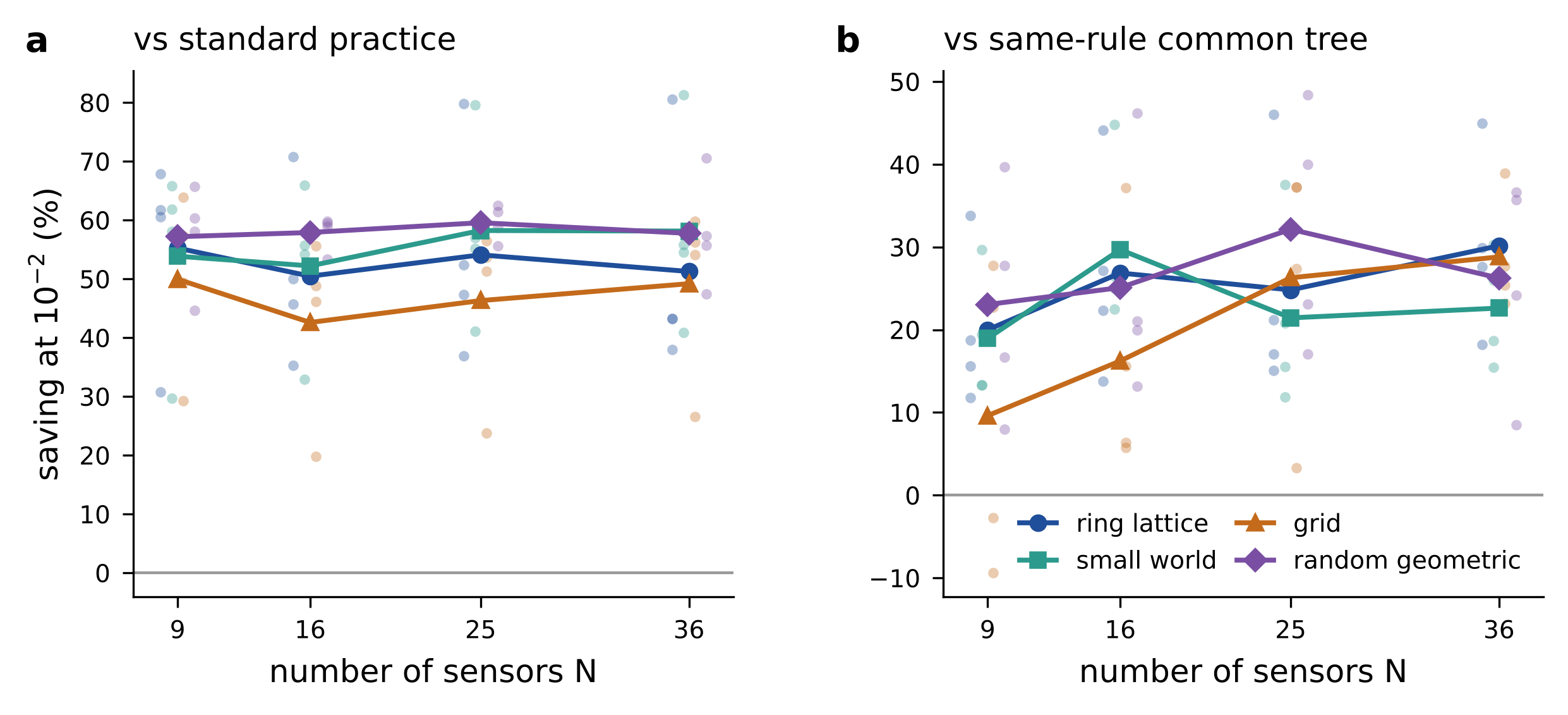}
\caption{Scaling with network size \(N\in\{9,16,25,36\}\) at \(\epsilon=10^{-2}\) under one tuned penalty scale per design: percentage saving of \(\SPT\) relative to (a) standard scalar-tuned ADMM and (b) the subtree curvature rule on the best common tree across four network families.}
\label{fig:nsweep}
\end{figure}

With one tuned penalty scale (Fig.~\ref{fig:nsweep}), the saving against standard practice stays between 51\% and 55\% on average as \(N\) grows from 9 to 36, and between 53\% and 69\% at \(\epsilon=10^{-3}\), without a loss in 127 comparisons; in the remaining one, the same-rule tree did not reach \(10^{-3}\) within 300 iterations. The share due to topology grows with the network. Against the same rule on the best common tree, the mean saving rises from 18\% at \(N=9\) to 25\%, 26\%, and 27\% at \(N=16\), 25, and 36. The only losses, four of 127, occur on the \(3\times3\) grid, whose diameter of four hops leaves little room for placement.

Against the strongest baseline, we test \(N=25\) and 36 on the small-world graph and the grid at three radar configurations. \(\SPT\) wins nine of the twelve comparisons, saving 3\% to 28\%, and loses three, by 3\% to 9\% (Table~\ref{tab:nsweep_strong}\insupp{}). All three losses occur at the \(90^\circ\) aperture with a \(5^\circ\) beam, where the optimized common trees finish one to three iterations earlier. The diameter grows slowly with \(N\), so the distance that placement saves stays at a few hops, and freely optimized penalties recover part of it on a well-chosen common tree.

\subsection{Alternatives to Full-Copy Consensus}
\label{sec:exp_formulation}

All preceding comparisons are within full-copy consensus. We now consider the alternatives mentioned in Section~\ref{sec:formulation}. Partial consensus can be cheaper when the profiles have exact zeros. This is the case for the radar with uniform beams: truncating the local domains at any threshold leaves the estimate unchanged, and each coordinate involves only one to eight sensors for apertures below \(360^\circ\) (Fig.~\ref{fig:radar_map}c). Partial consensus restricts agreement on each coordinate to its exact support~\cite{mota2015local} and is then far cheaper. For the total variation problem of Section~\ref{sec:exp_exact}, sharing each coordinate only along the path from its owner to a hub that holds the regularizer reaches \(10^{-2}\) with 16 edge iterations per coordinate, including the final broadcast, against 128 to 160 for \(\SPT\) and 144 to 168 for the best common tree, a factor of eight to ten. The savings of \(\SPT\) with uniform beams therefore apply only within full-copy designs.

With realistic beams, no profile vanishes. Keeping each sensor's coordinates down to 1\% of its peak changes the radar estimate by 0.3\% to 24\%; keeping them down to 0.1\% still changes it by up to 6\% while involving 10 to 16 of the 16 sensors per coordinate. Partial consensus then either biases the estimate or reduces to full-copy consensus, for which the proposed design is intended.

When the operators are public and the back-projected data \(c_i\) may be relayed, a reduction and broadcast over a breadth-first tree solves the quadratic problem with \(4n(N-1)\) real scalars. This is \(N-1=15\) edge iterations per coordinate, 13 to 105 times less than \(\SPT\) on the radar configurations, and 9 to 66 times less even if the gain patterns and sampling masks must also be relayed. Message passing schemes such as Gaussian belief propagation~\cite{shental2008gabp} offer further alternatives that we do not analyze. A non-quadratic data term alone does not change this conclusion: with a robust Huber data term on radar sectors whose data separate by coordinate, an owner can solve locally and broadcast its result, and aggregating the raw data is again far cheaper than any full-copy design.

Consensus ADMM, and therefore the proposed design, is appropriate only when the measurements \(y_i\), and the back-projected data \(c_i\) derived from them, must stay at the sensors. The design itself assumes that the operator metadata are public. We note that keeping the raw data local does not give a formal privacy guarantee, since intermediate ADMM iterates can leak information about local measurements.

\section{Discussion}
\label{sec:discussion}

Theorem~\ref{thm:optimal} gives an exact ratio against common trees under its coverage and accuracy assumptions, and bounds against common graphs with more edges. The experiments also show how much of the saving can be reproduced by changing the penalties alone. Comparing a scalar penalty with the same subtree rule on a common tree separates the effect of the penalty assignment from that of the routes. Independent tuning on each support provides a stronger empirical comparison, but the numerical search does not certify the best possible common design.

Our coupled experiments evaluate \(16\times16\) images on networks of up to 36 sensors using simulated radar apertures, a discrete four-point grid for selecting \(\omega\), and a heuristic spectral envelope for the probe run. When the operators do not commute, \(\SPT\) is a heuristic without a certificate of optimality. Possible extensions include (i) perturbation bounds around the binomial front for concentrated, nonzero sensitivity profiles and multi-sensor overlap under \(\omega<2\); (ii) convergence conditions for \(\omega=2\) under non-commuting operators; (iii) redundant routing topologies for lossy communication links~\cite{kar2008topology,bastianello2021lossy}; and (iv) hybrid partial and full consensus topologies for partially separable imaging models.

\section{Conclusions}
\label{sec:conclusion}

In this paper, we have presented a joint design of communication trees and ADMM penalties for decentralized imaging, in which each image coefficient has its own spanning tree. For separable quadratic reconstruction with one measuring sensor per coefficient, the optimal design uses the fewest possible links per coefficient and makes every estimate exact as soon as information can reach it. The minimum budget depends on the physical distances from the active owners. When all sensors own active coefficients and \(\epsilon<N^{-1/2}\), strict savings over every common support are equivalent to an increase in diameter on every spanning tree.

With several measuring sensors, optimizing the collection and distribution distances gives a guarantee on uniform settling time. For coupled sensing, the same measurements guide graph construction through their local sensitivities, but the communication gains are empirical. The radar experiments show the largest gains over independently tuned common designs on the ring lattice, and smaller gains, including individual losses, on the grid and the random geometric network.

\appendices
\makeatletter
\let\mainthesubsection\thesubsection
\let\mainthesubsectiondis\thesubsectiondis
\renewcommand{\thesubsection}{\thesection.\arabic{subsection}}
\renewcommand{\thesubsectiondis}{\thesubsection}
\makeatother

\section{Proofs for Sections~\ref*{sec:model} and~\ref*{sec:problem}}
\label{app:model}

We prove the results in the order in which they appear, with the notation of the sections that state them.

\subsection{Proof of Proposition~\ref*{prop:separation}}
\label{app:separation}

\begin{IEEEproof}
In the basis \(U\), the objective becomes a sum over \(i,r\) of \(g_{i,r}|\xi_{i,r}|^2/2-\Real(\overline{c_{i,r}}\,\xi_{i,r})\). At consensus, minimizing the sum over \(i\) gives \(\widehat\xi_r\). The matrix in~\eqref{eq:node_update_general} is diagonal, so its \(r\)th equation gives the node update, which together with~\eqref{eq:relaxed} involves only coordinate \(r\).
\end{IEEEproof}

\subsection{Proof of Lemma~\ref*{lem:payload}}
\label{app:payload}

\begin{IEEEproof}
A connected graph on \(N\) vertices has at least \(N-1\) edges, with equality only for trees.
\end{IEEEproof}

\section{Proofs for Section~\ref*{sec:theory_bounds}}
\label{app:single}

Throughout this appendix, the problem separates as in Proposition~\ref{prop:separation}, and all iterations start from zero.

\subsection{Proof of Lemma~\ref*{lem:propagation}}
\label{app:propagation}

\begin{IEEEproof}
We show by induction that at iteration \(k\) the edge and dual variables vanish on every edge whose endpoints both lie at distance at least \(k\) from \(\Scal_r\). This holds at \(k=0\), where all variables are zero. Suppose it holds at \(k\). A node at distance at least \(k+1\) has \(c_{i,r}=0\), and all its neighbors lie at distance at least \(k\), so every term in the numerator of~\eqref{eq:node_update} is zero and \(\xi_{i,r}^{k+1}=0\). By~\eqref{eq:relaxed}, edges between two such nodes keep zero copies and duals, which is the claim at \(k+1\). Each node still at zero contributes \(1/N\) to \((E_r^k)^2\).
\end{IEEEproof}

\subsection{Proof of Lemma~\ref*{lem:recurrence}}
\label{app:recurrence}

\begin{IEEEproof}
We prove (a) by induction on \(k\), following the order of the ADMM updates, and read off (b) from the same updates. We drop the index \(r\). Since \(v_e=u_{pe}=-u_{qe}\), the parent end of \(e\) uses \(z_e-v_e\) in its node update and the child end uses \(z_e+v_e\). At \(k=0\) all variables are zero and (a) holds. Assume (a) at iteration \(k\).

\step{Step 1: node update.}
Take \(q\ne s\) with parent edge \(f=(p,q)\) and child edges \(e=(q,q')\). By (a), each child edge contributes \(\tau_e(z_e^k-v_e^k)=0\), while the parent edge contributes \(\tau_f(z_f^k+v_f^k)=2S(q)z_f^k\). Since \(c_q=0\) and, by~\eqref{eq:subtree}, the denominator is \(g_q+S(q)+\sum_{q'}S(q')=2S(q)\),
\begin{equation}
  \xi_q^{k+1}=\frac{2S(q)z_f^k}{2S(q)}=z_f^k.
  \label{eq:child}
\end{equation}
At the root, every incident edge is a child edge and contributes zero, so
\begin{equation}
  \xi_s^{k+1}=\frac{c_s}{g_s+\sum_{q'}S(q')}=\frac{c_s}{\sum_ig_i}=\widehat\xi.
  \label{eq:root}
\end{equation}

\step{Step 2: edge and dual updates.}
On \(e=(p,q)\), subtract the two updates in~\eqref{eq:relaxed} and use (a) and~\eqref{eq:child},
\[
  z_e^{k+1}-v_e^{k+1}=(z_e^k-v_e^k)+\omega\bigl(\xi_q^{k+1}-z_e^k\bigr)=0.
\]
This is (a) at iteration \(k+1\) and completes the induction.

\step{Step 3: recurrence in depth.}
Equation~\eqref{eq:root} gives \(e(0,k)=0\) for \(k\ge1\), and~\eqref{eq:child} with \(z_f^0=0\) gives \(e(d,1)=1\) for \(d\ge1\). For \(k\ge1\), apply~\eqref{eq:child} at iteration \(k+1\), then the first line of~\eqref{eq:relaxed}, and then~\eqref{eq:child} at iteration \(k\),
\[
  \xi_q^{k+1}=z_f^k=(1-\omega)z_f^{k-1}+\tfrac\omega2(\xi_p^k+\xi_q^k)=\Bigl(1-\frac\omega2\Bigr)\xi_q^k+\frac\omega2\,\xi_p^k.
\]
Subtracting from \(\widehat\xi\) and dividing by it gives~\eqref{eq:recurrence}, by induction on \(k\), since \(p\) lies one level above \(q\).
\end{IEEEproof}

\subsection{Proof of Theorem~\ref*{thm:binomial}}
\label{app:binomial}

\begin{IEEEproof}
It suffices to show that \(T_{k-1}^\omega(d)\) satisfies the recurrence and the boundary values of \(e(d,k)\) in Lemma~\ref{lem:recurrence}(b), since these determine \(e\) uniquely. Conditioning \(\Bin(m+1,\frac\omega2)\) on its first trial gives Pascal's rule,
\[
  T_{m+1}^\omega(d)=\Bigl(1-\frac\omega2\Bigr)T_m^\omega(d)+\frac\omega2\,T_m^\omega(d-1),\qquad d\ge1,
\]
which is~\eqref{eq:recurrence} with \(m=k-1\). The boundary values agree as well: \(T_{k-1}^\omega(0)=0\) for all \(k\ge1\), and \(T_0^\omega(d)=1\) for \(d\ge1\). Hence \(e(d_i,k)=T_{k-1}^\omega(d_i)\), and substituting into~\eqref{eq:error} gives the error formula.
\end{IEEEproof}

\subsection{Proof of Corollary~\ref*{cor:hitting}}
\label{app:hitting}

\begin{IEEEproof}
On the owner trees, substitute the physical distances into~\eqref{eq:bin_error}. At \(\omega=2\) the squared tails are the indicators counted by \(u_s(k;\Ephys)\) in~\eqref{eq:kappa}.
\end{IEEEproof}

\subsection{Proof of Theorem~\ref*{thm:optimal}}
\label{app:optimal}

\begin{IEEEproof}
Each part pairs a lower bound from Section~\ref{sec:bounds} with a design that Theorem~\ref{thm:binomial} evaluates exactly.

\step{Part (a): the lower bound is attained.}
By~\eqref{eq:joint_floor}, no design in \(\Fspec\) costs less than \(4n(N-1)\kappa_\epsilon(\Ephys)\). The design \(\SPT\) uses \(N-1\) links per coefficient, and at \(\theta=1\), \(\omega=2\) it stops at \(\kappa_\epsilon(\Ephys)\) by Corollary~\ref{cor:hitting}. It therefore attains both factors of the bound.

\step{Part (b): designs on a common support.}
\emph{Lower bound.} On a common support \(\Ecal_0\) the payload per iteration is \(4n|\Ecal_0|\), and Lemma~\ref{lem:propagation} requires at least \(\kappa_\epsilon(\Ecal_0)\) iterations. Minimizing the product over connected supports gives the left side of~\eqref{eq:common}.
\emph{Upper bound.} Fix any common tree \(\Tcal\). For each coefficient, root this same tree at its owner to compute the penalties; changing the root changes the penalties without changing any link. Theorem~\ref{thm:binomial} at \(\omega=2\) gives \((E_r^k)^2=u_{s(r)}(k;\Tcal)/N\), so \(K_\epsilon=\kappa_\epsilon(\Tcal)\). Minimizing over trees gives the right side.

\step{Part (c): comparison of diameters.}
Since \(N\epsilon^2<1\), the integer count in~\eqref{eq:kappa} must be zero, that is, every sensor must have been reached. Every sensor is an active owner, so the maximum distance ranges over all pairs and
\begin{equation}
  \kappa_\epsilon(\Ecal)=1+\max_{s,i\in\Vcal}\dist_{\Ecal}(i,s)=1+\diam(\Ecal).
  \label{eq:kappadiam}
\end{equation}
Part (a) then gives \(\Bspec(\epsilon)=4n(N-1)(D+1)\). Two cases remain.

\emph{If \(D_{\Tcal}=D\),} some spanning tree has diameter \(D\). By part (b), it attains \(4n(N-1)(D+1)\) as a common tree. Since \(\Fcom\subseteq\Fspec\), the two optima are equal.

\emph{If \(D_{\Tcal}>D\),} a common support is either a tree or contains a cycle. By part (b), the best common tree costs \(4n(N-1)(D_{\Tcal}+1)\). A connected support with a cycle has at least \(N\) edges and diameter at least \(D\), so it costs at least \(4nN(D+1)\). Both exceed \(\Bspec(\epsilon)\). Dividing the smaller of the two by \(\Bspec(\epsilon)\) gives the lower bound in~\eqref{eq:gain}, and the best common tree gives the upper bound.
\end{IEEEproof}

\subsection{Proof of Proposition~\ref*{thm:dominance}}
\label{app:dominance}

\begin{IEEEproof}
Both errors are given by~\eqref{eq:bin_error}, so it suffices to compare depths. Tree distances are at least physical distances, and \(T_{k-1}^\omega\) is nondecreasing in its second argument, which proves \(E_r^k(\Tcal)\ge E_r^k(\Tcal_{s(r)})\). Taking the maximum over coefficients gives the inequality for the stopping times, and both designs use \(N-1\) edges per coefficient, so the budgets are ordered in the same way.

For strictness, pick a physical edge \((u,v)\notin\Tcal\) and a coefficient owned by \(u\) with \(\widehat\xi_r\ne0\). Then \(\dist_{\Tcal}(u,v)\ge2\), and
\[
  T_{k-1}^\omega(2)-T_{k-1}^\omega(1)=\Pr\bigl[\Bin(k-1,\tfrac\omega2)=1\bigr]=(k-1)\tfrac\omega2\bigl(1-\tfrac\omega2\bigr)^{k-2},
\]
which is positive at \(k=2\) for every \(\omega\), and at every \(k\ge2\) when \(\omega<2\).
\end{IEEEproof}

\section{Proof for Section~\ref*{sec:several}}
\label{app:multi}

We use the setting and notation of Section~\ref{sec:several}: one coefficient, a tree rooted at \(o\), \(\theta=1\), and \(\omega=2\).

\subsection{Proof of Theorem~\ref*{thm:settle}}
\label{app:settle_proof}

\begin{IEEEproof}
For (a), we rewrite the iteration as messages traveling up and down the tree (Step 1), show that upward messages accumulate the data one level at a time (Step 2), and follow one datum from its source up to the root and down to one destination (Step 3). Parts (b) and (c) then compare tree depths with physical distances (Steps 4 and 5).

\step{Step 1: messages on the tree.}
On the edge from parent \(p\) to child \(q\), let \(m_q^{\dn}=z+v\) be the message that \(q\) uses and \(m_q^{\up}=z-v\) the message that \(p\) uses. At \(\omega=2\), the updates~\eqref{eq:relaxed} become reflections,
\begin{equation}
  m_q^{\dn,k+1}=2\xi_p^{k+1}-m_q^{\up,k},\qquad m_q^{\up,k+1}=2\xi_q^{k+1}-m_q^{\dn,k}.
  \label{eq:pr_messages}
\end{equation}
By~\eqref{eq:subtree}, the denominator of the node update~\eqref{eq:node_update} is \(2S(q)\) at \(q\ne o\) and \(S(o)\) at the root. With sums over the children \(q'\),
\begin{equation}
  \xi_q^{k+1}=\frac{c_q+S(q)m_q^{\dn,k}+\sum_{q'}S(q')m_{q'}^{\up,k}}{2S(q)},\qquad
  \xi_o^{k+1}=\frac{c_o+\sum_{q'}S(q')m_{q'}^{\up,k}}{S(o)}.
  \label{eq:pr_node}
\end{equation}

\step{Step 2: collection toward the root.}
Substitute the first expression of~\eqref{eq:pr_node} into the second update of~\eqref{eq:pr_messages}. The downward message cancels, as in~\cite{zhang2017pdmm}, and
\begin{equation}
  S(q)m_q^{\up,k+1}=c_q+\sum_{q'}S(q')m_{q'}^{\up,k}.
  \label{eq:upward}
\end{equation}
Each iteration thus incorporates one more level of descendants. By induction from zero, \(S(q)m_q^{\up,k}\) is the sum of \(c_i\) over the nodes \(i\in\sub(q)\) with \(\dist_{\Tcal}(i,q)\le k-1\). At the root, \(\xi_o^k=S(o)^{-1}\sum_{i:\,d_i\le k-1}c_i\), which is exact from iteration \(1+\max_{j\in\Scal}d_j\).

\step{Step 3: one source, one destination.}
We first relate a child to its parent. Combining~\eqref{eq:pr_node} and~\eqref{eq:upward} gives \(\xi_q^k=\frac12m_q^{\dn,k-1}+\frac12m_q^{\up,k}\), and the first update of~\eqref{eq:pr_messages} gives \(m_q^{\dn,k-1}=2\xi_p^{k-1}-m_q^{\up,k-2}\). With all variables zero at nonpositive iterations,
\begin{equation}
  \xi_q^k=\xi_p^{k-1}+\tfrac12\bigl(m_q^{\up,k}-m_q^{\up,k-2}\bigr).
  \label{eq:parent_identity}
\end{equation}
By linearity it suffices to place a unit datum at a single \(j\in\Scal\), for which \(\widehat\xi=1/S(o)\). Let \(o=q_0,q_1,\dots,q_d=q\) be the tree path to \(q\), so \(d=d_q\), and let \(q_1,\dots,q_\ell\) be the nodes on it that are ancestors of \(j\) or \(j\) itself. By Step 2, \(m_{q_l}^{\up,k}-m_{q_l}^{\up,k-2}\) equals \(1/S(q_l)\) when \(l\le\ell\) and \(d_j-l\in\{k-2,k-1\}\), and zero otherwise. Unrolling~\eqref{eq:parent_identity} along the path gives
\begin{equation}
  \xi_q^k=\frac{\one_{\{k\ge d_j+d_q+1\}}}{S(o)}+\sum_{l=1}^\ell\frac{\one_{\{k\in\{d_j+d_q-2l+1,\;d_j+d_q-2l+2\}\}}}{2S(q_l)}.
  \label{eq:pair_trajectory}
\end{equation}
The first term is the contribution that travels \(d_j\) hops up to the root and \(d_q\) hops down. It gives \(\xi_q^k=\widehat\xi\) for all \(k\ge d_j+d_q+1\).

It remains to check whether the pair \((j,q)\) can settle earlier. At \(k=d_j+d_q\), \(\xi_q^k\) equals \(1/(2S(q_1))\) if \(\ell\ge1\) and zero otherwise. This equals \(\widehat\xi\) exactly when \(j\) and \(q\) lie in the same root branch and \(S(q_1)=S(o)/2\), that is, when \(j,q\in B\). In that case \(\xi_q^k=\widehat\xi\) also at \(k=d_j+d_q-1\). At \(k=d_j+d_q-2\), if \(k\ge1\), the value is \(1/(2S(q_2))>\widehat\xi\) if \(\ell\ge2\), since \(S(q_2)<S(q_1)\), and zero otherwise. The pair therefore settles at \(1+d_j+d_q-2\,\one_{\{j,q\in B\}}\) and no earlier. All data vectors supported on \(\Scal\) settle exactly when every unit datum has settled, so taking the maximum over pairs proves the equality in~\eqref{eq:settle}. The bound follows because the indicator is nonnegative, with equality when \(B=\varnothing\).

\step{Step 4: lower bound \(1+L\).}
Choose \(j\in\Scal\) and \(q\in\Vcal\) at physical distance \(L\), and consider two data vectors that differ only at \(j\). By linearity, the difference of their iterates is the trajectory of a single datum at \(j\). The induction in the proof of Lemma~\ref{lem:propagation} uses only that the data vanish away from the source, so this difference is zero at \(q\) through iteration \(L\). The centralized values differ by \(\Delta c_j/S(o)\ne0\), so the two estimates at \(q\) cannot both be correct.

\step{Step 5: upper bound \(1+2L\).}
Every spanning tree satisfies \(d_i\ge\dist_{\Gphys}(o,i)\), and \(\Tcal_o\) attains equality for all \(i\) simultaneously. For each root, the smallest value of the bound in~\eqref{eq:settle} is therefore \(1+\Phi(o)\), and minimizing over roots gives \(1+\Phi(o^\star)\). For any \(o\in\Scal\), every sensor lies within distance \(L\) of \(o\), so both maxima in~\eqref{eq:phi} are at most \(L\). By optimality, \(\Phi(o^\star)\le\Phi(o)\le2L\). Together with (a) and (b), this gives~\eqref{eq:factor}.
\end{IEEEproof}

\section{Proofs for Section~\ref*{sec:construction}}
\label{app:construction}

\subsection{Proof of Lemma~\ref*{lem:profiles}}
\label{app:profiles}

\begin{IEEEproof}
We rewrite the two factors of \(H_i\) as convolutions. Multiplication by \(g_i\) in space is circular convolution in frequency, \((FG_iF^*)_{k,r}=n^{-1/2}\hat g_i(k-r)\), and frequency sampling is convolution in space, \((F^*P_i^*P_iF)_{p,q}=\psi_i(p-q)\). Substituting both into~\eqref{eq:info} gives the entries, and \(\psi_i(0)=|\Omega_i|/n\) gives the diagonals.
\end{IEEEproof}

\subsection{Proof of Remark~\ref*{rem:fixed}}
\label{app:fixed}

\begin{IEEEproof}
We show that a fixed point satisfies the optimality condition of~\eqref{eq:central}. At a fixed point, the dual update leaves \(v_{e,r}\) unchanged, so the two endpoint estimates on every active edge agree. Each \(\Ecal_r\) is connected, so all copies of each coordinate are equal, and the copy update gives \(z_{e,r}\) the same value. Now sum the node equations~\eqref{eq:node_update_general} over the sensors. The penalty terms cancel at consensus, and the two dual contributions on each edge cancel because \(u_{ie,r}=-u_{je,r}\). What remains is \(\sum_i(\widetilde H_i+\frac\alpha NI_n)\xi=\sum_ic_i\), which is the centralized optimality condition in the basis \(U\). Strict convexity makes its solution unique.
\end{IEEEproof}

\subsection{Proof of Proposition~\ref*{prop:complexity}}
\label{app:complexity}

\begin{IEEEproof}
We bound the cost of the lines of Algorithm~\ref{alg:spt} in turn.

\step{Part (a), distances (line~\ref{ln:dist}).} One breadth-first search per node costs \(O(N(N+|\Ephys|))\).

\step{Part (a), profiles (line~\ref{ln:profile}).} In pixel coordinates, \(h^{\mathrm{pix}}_{i,p}\) in~\eqref{eq:pix_profile} costs \(O(n)\) per node. In Fourier coordinates, \(h^{\mathrm{Fou}}_{i,\cdot}\) in~\eqref{eq:fou_profile} is the circular correlation of the indicator of \(\Omega_i\) with \(|\hat g_i|^2\); computing \(\hat g_i\) and the correlation takes a constant number of fast Fourier transforms, \(O(n\log n)\) per node. Over \(N\) nodes this gives \(O(Nn)\) or \(O(Nn\log n)\).

\step{Part (a), grouping (line~\ref{ln:group}):} The maximum and the threshold test cost \(O(N)\) per coordinate, and hashing each set of size at most \(s\) groups the coordinates in \(O(ns)\subseteq O(nN)\) expected time.

\step{Part (a), roots, trees, and penalties (lines~\ref{ln:root}--\ref{ln:pen}):} For each group, evaluating the objective of~\eqref{eq:centre} at all \(N\) candidate roots costs \(O(Ns)\) with the precomputed distances, where \(s\ge1\) covers groups with an empty set, and a breadth-first tree costs \(O(N+|\Ephys|)\), for \(O(G(Ns+|\Ephys|))\) over all groups. When Theorem~\ref{thm:settle}(c) applies, \(o^\star\) costs \(O(N|\Scal_r|)\subseteq O(Ns)\) per group, after the eccentricities are computed once in \(O(N^2)\). A post-order pass accumulates \(S_r(q)\) for all \(q\) in \(O(N)\) per coordinate, \(O(nN)\) in total.

\step{Part (a), memory:} The profiles occupy \(O(Nn)\), the group trees \(O(GN)\), and the penalties \(n(N-1)\).

\step{Part (b), counts in closed form:} For \(\omega=2\),~\eqref{eq:settle} needs the largest depth in \(\Scal_r\), the largest depth overall, and, if a root branch has half the curvature, the same maxima inside and outside that branch, all available from one pass over the tree in \(O(N)\). For \(\omega=1\), for each owner and each \(k\le K_\epsilon\), the sum in~\eqref{eq:spt_hitting} has \(N\) terms, and the binomial tails \(T_{k-1}^1(d)\) for \(d\le D\) follow from Pascal's rule in \(O(D)\) per \(k\). There are at most \(N\) owners, which gives \(O(N^2K_\epsilon)\) in total.

\step{Part (b), probe runs (line~\ref{ln:probe}):} Factoring the \(n\times n\) node matrices costs \(O(Nn^3)\) once per basis, which also covers the reference solution \(\widehat x^{\mathrm p}\). A run stops after \(m_U\) iterations, whether or not it has met the tolerance. Each iteration performs the \(N\) node updates~\eqref{eq:node_update_general}, each applying a factored matrix in \(O(n^2)\); edge and dual updates cost \(O(n)\) per edge and are dominated by the node updates.
\end{IEEEproof}

\section{Further Propagation Examples}
\label{sup:examples}

\begin{figure}[t]
\centering
\includegraphics[width=0.72\linewidth]{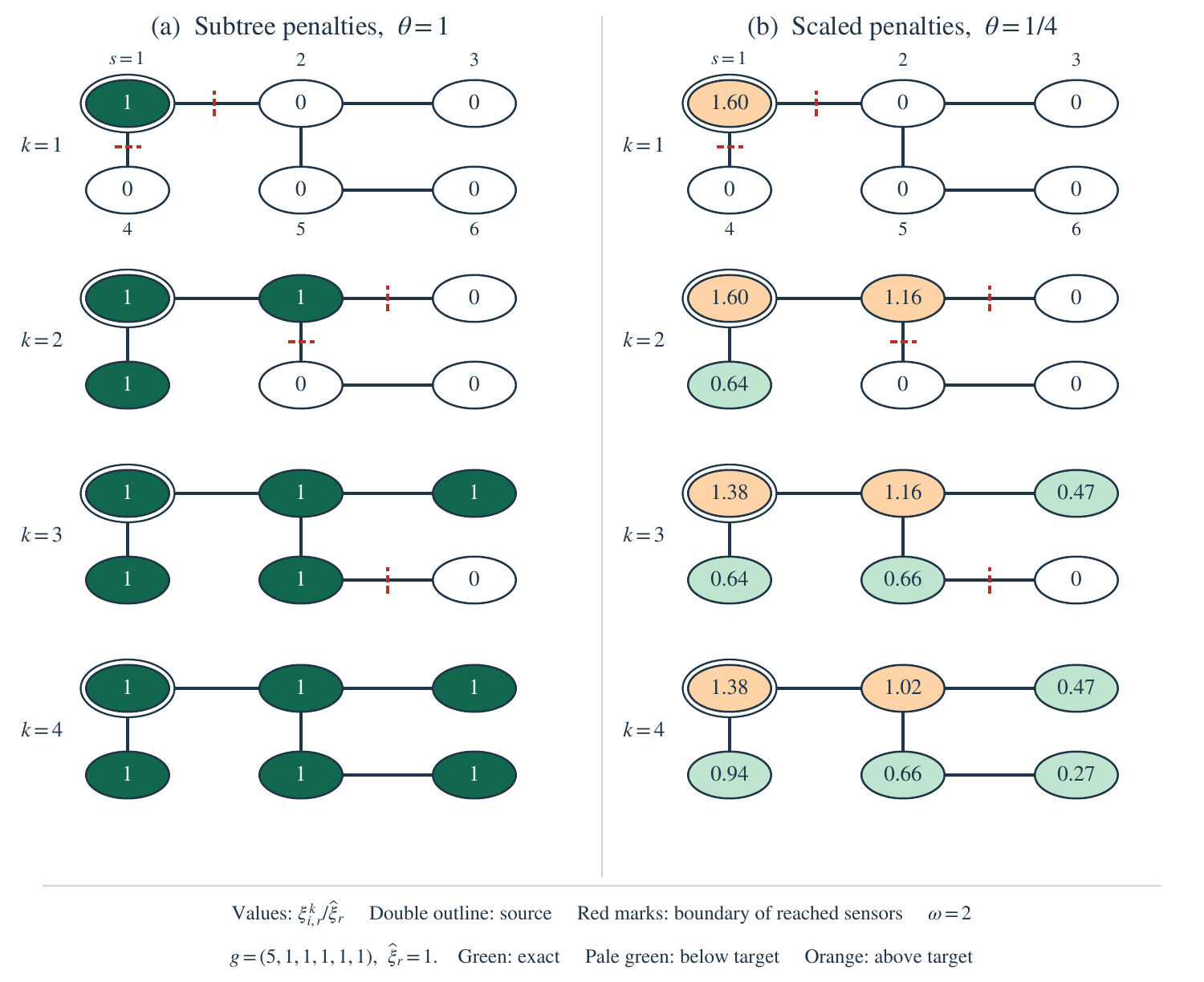}
\caption{Effect of scaling the penalties on a fixed tree. Only sensor 1 measures \(r\), with \(c_{1,r}=10\) and all other data terms zero. Labels outside the nodes identify sensors in the first row. Values inside the nodes are normalized estimates rounded to two decimal places. The red marks coincide in both panels because the routes are unchanged.}
\label{fig:scale}
\end{figure}

Fig.~\ref{fig:scale} illustrates a remark in Section~\ref{sec:primitives}. It uses the tree of Fig.~\ref{fig:spt_grid} with \(\omega=2\) and varies only the penalty scale \(\theta\). In both runs the first nonzero estimate reaches sensor 6 at iteration four, but only the run with \(\theta=1\) is exact at that iteration.

\begin{figure}[t]
\centering
\includegraphics[width=0.68\linewidth]{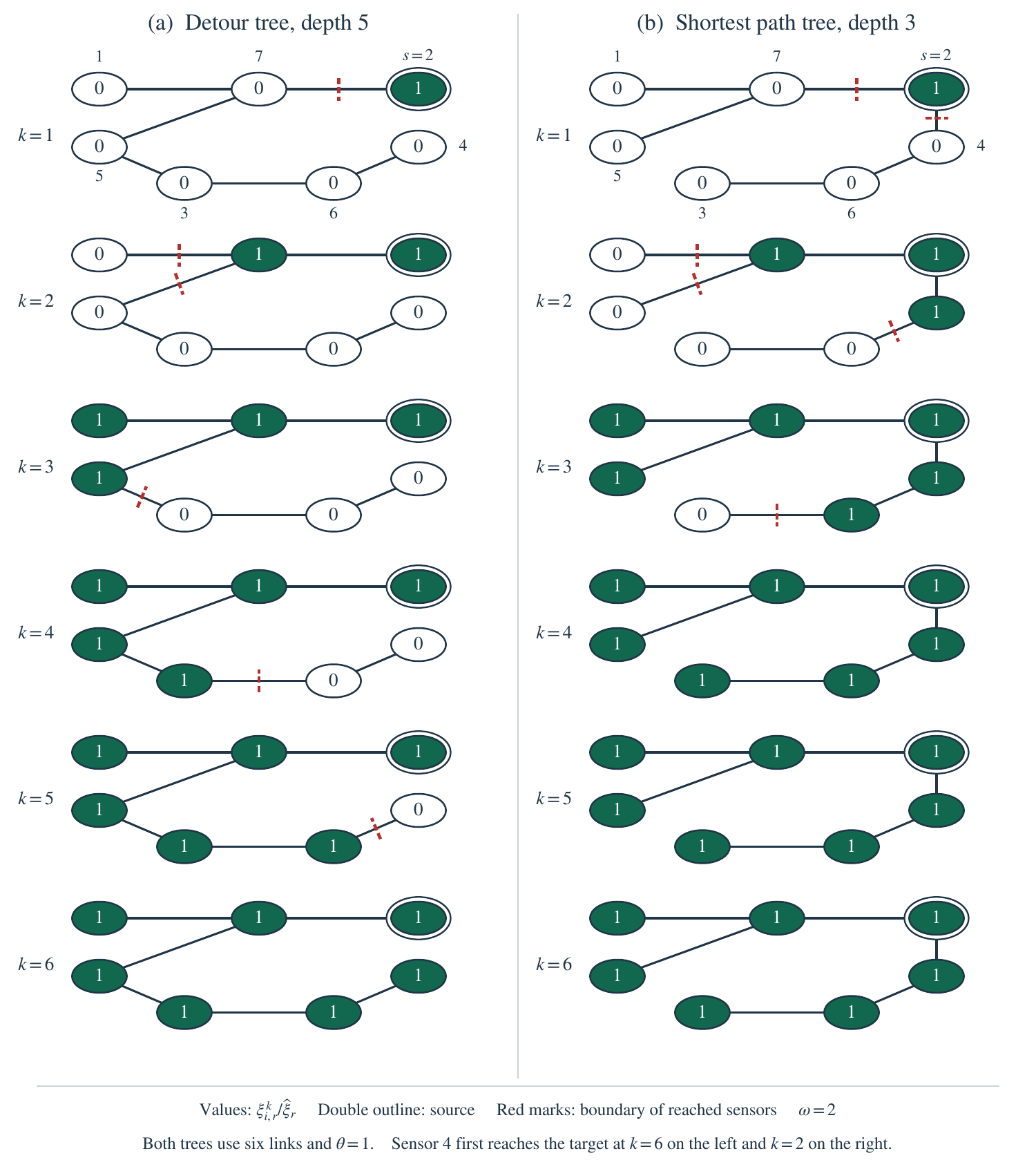}
\caption{Propagation on two spanning trees of the same physical graph with \(\theta=1\) and \(\omega=2\). Labels outside the nodes give sensor indices in the first row. Each green node holds the exact estimate. The last sensor reached is 4 in (a) and 3 in (b). For a collection of coefficients the overall stopping time depends on the slowest coefficient.}
\label{fig:routes}
\end{figure}

Fig.~\ref{fig:routes} illustrates a remark in Section~\ref{sec:dominance} and isolates the effect of the tree for one coefficient measured by sensor 2. Replacing link \((5,3)\) with \((2,4)\) shortens the route to sensor 4 from five hops to one. The most distant sensor is now sensor 3, three hops from the source. Both trees use six links, so reducing the settling time from six iterations to four reduces the scalar cost of solving this coefficient alone by one third.

\section{Design Effort}
\label{sup:complexity}

Table~\ref{tab:effort} compares offline design effort in simulated ADMM iterations, each consisting of \(N\) local node updates~\eqref{eq:node_update_general}, for the \(N=16\) small-world radar benchmark. The common baseline of Sections~\ref{sec:exp_strong} and~\ref{sec:exp_nsweep} judged only three candidates per configuration, two ranked trees and the full graph, at a combined cost of about \(8\times10^4\) simulated iterations, out of between \(10^5\) and \(10^{10}\) spanning trees of these networks. Optimizing the penalties on the constructed trees, which produced the results of Table~\ref{tab:radar_map_strong}, costs as much as optimizing any one candidate. This refinement is optional: with the subtree curvature rule and one tuned scale, the constructed trees already save about half of the communication relative to a tuned scalar penalty (Section~\ref{sec:exp_radar_map}).

\begin{table*}[t]
\centering
\caption{Offline Design Effort}
\label{tab:effort}
\footnotesize
\begin{tabular}{lrr}
\toprule
design step & simulated iterations & gradient evaluations\\
\midrule
\(\SPT\): supports and subtree-curvature penalties & 0 & 0\\
\(\SPT\): probe runs in both candidate bases & 103 & 0\\
\midrule
optional: optimization of penalties on the \(\SPT\) supports & 29{,}973 & 582\\
common baseline: optimization of common tree 1 & 31{,}801 & 519\\
common baseline: optimization of common tree 2 & 27{,}967 & 432\\
common baseline: optimization of the full graph & 19{,}667 & 450\\
\bottomrule
\end{tabular}
\tabnote{Simulated ADMM iterations for the \(N=16\) small-world radar model (\(w_\Omega=90^\circ\), \(w_g=5^\circ\), \(\epsilon=10^{-2}\)). Penalty optimization requires centralized access to all sensor operators, whereas \(\SPT\) constructs its trees and subtree penalties locally from public metadata without simulation.}
\end{table*}

\section{Other Regularizers}
\label{sup:tv}

\subsection{Quadratic Smoothness}

One can add \(\frac12x^*L_{\mathrm{img}}x\) to~\eqref{eq:central}, where \(L_{\mathrm{img}}=\beta(D_h^*D_h+D_v^*D_v)\), \(\beta\ge0\), and \(D_h\), \(D_v\) are horizontal and vertical finite differences. This penalizes the sum of squared differences between adjacent pixels. If \(U^*L_{\mathrm{img}}U=\diag(\ell_1,\dots,\ell_n)\), replace \(\alpha\) by \(\alpha+\ell_r\) in the scalar formulas. Periodic differences satisfy this condition in the Fourier basis.

\subsection{Total Variation}

To test whether the trees remain useful when the objective no longer separates, we add isotropic total variation (TV) to the ridge objective on a \(3\times3\) sensor grid. For periodic differences \(D_h\), \(D_v\), define
\[
  \TV(x)=\sum_{p=1}^n\sqrt{|(D_hx)_p|^2+|(D_vx)_p|^2}.
\]
Unlike the quadratic penalty above, TV sums gradient magnitudes. The reference solution for this experiment is
\begin{equation}
  x_\lambda^\star=\argmin_{x\in\C^n}\Bigl\{\sum_i\frac{\|A_ix-y_i\|_2^2}{2\sigma_i^2}+\frac\alpha2\|x\|_2^2+\lambda\TV(x)\Bigr\},\qquad\lambda\ge0,
  \label{eq:tv_experiment}
\end{equation}
with \(x_0^\star=x^\star\). With equal shares of the regularizer, the local objective acquires the term \((\lambda/N)\TV(U\xi_i)\). For \(\lambda>0\) the linear system~\eqref{eq:node_update_general} alone no longer solves the node problem, and the Fourier coefficients interact, so the iteration counts in Table~\ref{tab:tv} are empirical.

We compare the proposed trees with all 192 common spanning trees. The estimate change is \(\|x_\lambda^\star-x_0^\star\|_2/\|x_0^\star\|_2\). Within each reported solver variant, all trees use eight links per coefficient, so the relative reduction in iterations equals the relative reduction in transmitted scalars. The proposed trees win or tie at every tested weight.

\begin{table*}[t]
\centering
\caption{Isotropic Total Variation Regularization}
\label{tab:tv}
\footnotesize
\begin{tabular}{lccccc}
\toprule
algorithm & \(\lambda\) & estimate change & \(\SPT\) & best common tree & saving\\
\midrule
split & 0 & 0\% & \textbf{13} & 14 & 7\%\\
standard & 1 & 4.1\% & \textbf{16} & 18 & 11\%\\
split & 1 & 4.1\% & \textbf{18} & 19 & 5\%\\
standard & 4 & 14.5\% & \textbf{20} & 21 & 5\%\\
split & 4 & 14.5\% & 21 & 21 & 0\%\\
\bottomrule
\end{tabular}
\tabnote{Iteration counts on a \(3\times3\) grid at \(\epsilon=10^{-2}\) for \(\SPT\) and the best of all 192 spanning trees, both using eight edges per coefficient.}
\end{table*}

\section{Penalty Optimization and Convergence Checks}
\label{sup:protocol}

Gradient-based penalty optimization parameterizes penalties in \(\log\tau\in[-9,9]\) and applies Adam (up to 150 steps per horizon, step size 0.08) using exact reverse-mode differentiation through the ADMM iterations. In coupled regimes this includes the dense local solves, and the derivatives were verified against finite differences to \(10^{-9}\). The search screens 16 initial scales before bisecting the iteration horizon. When penalties vary across coordinates, the penalty operator of an edge is \(U\diag(\tau_{e,1},\dots,\tau_{e,n})U^*\), which is why common-graph designs depend on \(U\).

To verify comparable convergence across competing designs, we monitor the best relative error reached one iteration below the reported count and the root-mean-square gradient at that point. In the comparison of Table~\ref{tab:radar_map_strong}, this error lies between \(1.00\times10^{-2}\) and \(2.5\times10^{-2}\) for every design, with gradients between \(2.5\times10^{-6}\) and \(3.1\times10^{-3}\). With relaxation (Table~\ref{tab:relaxed}), values of \(\omega\) near two make the fronts sharp, and the error is larger, between \(1.0\times10^{-2}\) and 0.17, with gradients between \(7\times10^{-7}\) and \(3.5\times10^{-3}\) for both sides. In the scaling comparison (Table~\ref{tab:nsweep_strong}), the error lies between \(1.0\times10^{-2}\) and \(1.3\times10^{-2}\).

\section{Detailed Results}
\label{sup:tables}

Tables~\ref{tab:sweep},~\ref{tab:relaxed}, and~\ref{tab:nsweep_strong} give the results summarized in Sections~\ref{sec:exp_exact},~\ref{sec:exp_relaxed}, and~\ref{sec:exp_nsweep}.

\begin{table*}[p]
\centering
\caption{Separable Problems with Independently Optimized Penalties}
\label{tab:sweep}
\footnotesize
\begin{tabular}{llrrrrrrrr}
\toprule
& & & \multicolumn{2}{c}{\(\SPT\)} & \multicolumn{2}{c}{best common tree} & \multicolumn{2}{c}{full graph} & \\
\cmidrule(lr){4-5}\cmidrule(lr){6-7}\cmidrule(lr){8-9}
network & sensing & \(\epsilon\) & \(K\) & \(MK\) & \(K\) & \(MK\) & \(K\) & \(MK\) & ratio\\
\midrule
grid \(5\times5\) & excl. & \(10^{-2}\) & 20 & 480 & 21 & 504 & 19 & 760 & 0.952\\
 & & \(10^{-3}\) & 24 & 576 & 25 & 600 & 21 & 840 & 0.960\\
 & & \(10^{-4}\) & 35 & 840 & 33 & 792 & 29 & 1160 & 1.061\\
grid \(5\times5\) & nbhd. & \(10^{-2}\) & 20 & 480 & 22 & 528 & 19 & 760 & 0.909\\
 & & \(10^{-3}\) & 25 & 600 & 25 & 600 & 21 & 840 & 1.000\\
 & & \(10^{-4}\) & 36 & 864 & 32 & 768 & 29 & 1160 & 1.125\\
grid \(6\times6\) & excl. & \(10^{-2}\) & 22 & 770 & 25 & 875 & 21 & 1260 & 0.880\\
 & & \(10^{-3}\) & 29 & 1015 & 31 & 1085 & 24 & 1440 & 0.935\\
 & & \(10^{-4}\) & 40 & 1400 & 39 & 1365 & 35 & 2100 & 1.026\\
grid \(6\times6\) & nbhd. & \(10^{-2}\) & 23 & 805 & 26 & 910 & 22 & 1320 & 0.885\\
 & & \(10^{-3}\) & 29 & 1015 & 30 & 1050 & 24 & 1440 & 0.980\\
 & & \(10^{-4}\) & 41 & 1435 & 40 & 1400 & 34 & 2040 & 1.025\\
RGG \(N=25\) & excl. & \(10^{-2}\) & 17 & 408 & 18 & 432 & 17 & 1054 & 0.944\\
 & & \(10^{-3}\) & 21 & 504 & 22 & 528 & 19 & 1178 & 0.955\\
 & & \(10^{-4}\) & 30 & 720 & 28 & 672 & 26 & 1612 & 1.071\\
RGG \(N=25\) & nbhd. & \(10^{-2}\) & 20 & 480 & 22 & 528 & 18 & 1116 & 0.960\\
 & & \(10^{-3}\) & 23 & 552 & 25 & 600 & 20 & 1240 & 0.960\\
 & & \(10^{-4}\) & 32 & 768 & 32 & 768 & 26 & 1612 & 1.059\\
\bottomrule
\end{tabular}
\tabnote{Penalties are optimized for every edge and coefficient. \(MK\) is the number of edges per coefficient times iterations. The ratio divides the cost of \(\SPT\) by the lowest cost among searched common trees, common trees with one or two added edges, and the full physical graph (values below 1 favor \(\SPT\)). In four cases, the best common support is a tree with added edges: on the random geometric graph under neighborhood ownership (\(MK=500,575,725\)) and on the \(6\times6\) grid under neighborhood ownership at \(\epsilon=10^{-3}\) (\(MK=1036\)).}
\end{table*}

\begin{table*}[p]
\centering
\caption{Comparison with Selected Relaxation}
\label{tab:relaxed}
\footnotesize
\setlength{\tabcolsep}{4pt}
\begin{tabular}{rrcrrrlrrrrr}
\toprule
& & & \multicolumn{3}{c}{\(\SPT\)} & \multicolumn{4}{c}{best common design} & saving & saving\\
\cmidrule(lr){4-6}\cmidrule(lr){7-10}
aperture & beam & basis & \(\omega\) & \(K\) & \(MK\) & design & \(\omega\) & \(K\) & \(MK\) & relaxed & plain\\
\midrule
\(22.5^\circ\) & uniform & F & 1.9 & 5 & 75 & tree & 2.0 & 7 & 105 & 29\% & 25\%\\
\(90^\circ\) & uniform & F & 2.0 & 6 & 90 & tree & 2.0 & 7 & 105 & 14\% & 21\%\\
\(180^\circ\) & uniform & F & 1.9 & 6 & 90 & tree & 2.0 & 7 & 105 & 14\% & 25\%\\
\(22.5^\circ\) & \(40^\circ\) & P & 1.9 & 25 & 375 & full graph & 1.9 & 14 & 448 & 16\% & 12\%\\
\(90^\circ\) & \(40^\circ\) & P & 1.5 & 21 & 315 & tree & 1.5 & 23 & 345 & 9\% & 9\%\\
\(180^\circ\) & \(40^\circ\) & P & 1.5 & 16 & 240 & tree & 1.5 & 16 & 240 & 0\% & 8\%\\
\(22.5^\circ\) & \(5^\circ\) & P & 2.0 & 14 & 210 & tree & 2.0 & 16 & 240 & 13\% & 10\%\\
\(90^\circ\) & \(5^\circ\) & P & 1.9 & 13 & 195 & tree & 1.9 & 15 & 225 & 13\% & 14\%\\
\(180^\circ\) & \(5^\circ\) & P & 1.9 & 12 & 180 & tree & 1.9 & 13 & 195 & 8\% & 13\%\\
\(360^\circ\) & \(5^\circ\) & P & 1.9 & 8 & 120 & tree & 1.9 & 7 & 105 & \(-14\)\% & 0\%\\
\(180^\circ\) & \(10^\circ\) & P & 1.9 & 13 & 195 & tree & 1.9 & 15 & 225 & 13\% & 15\%\\
\(360^\circ\) & \(10^\circ\) & P & 2.0 & 8 & 120 & tree & 2.0 & 7 & 105 & \(-14\)\% & 0\%\\
\bottomrule
\end{tabular}
\tabnote{Small-world network at \(\epsilon=10^{-2}\). The relaxation \(\omega\in\{1,1.5,1.9,2\}\) is selected jointly with penalties optimized for every edge and coordinate. The final column repeats the plain ADMM (\(\omega=1\)) savings from Table~\ref{tab:radar_map_strong}.}
\end{table*}

\begin{table*}[p]
\centering
\caption{Strongest Baseline for Different Network Sizes}
\label{tab:nsweep_strong}
\footnotesize
\setlength{\tabcolsep}{3.5pt}
\begin{tabular}{rlrrrrrrrrrr}
\toprule
& & & \multicolumn{3}{c}{\(90^\circ\), uniform} & \multicolumn{3}{c}{\(90^\circ\), \(5^\circ\)} & \multicolumn{3}{c}{\(180^\circ\), \(10^\circ\)}\\
\cmidrule(lr){4-6}\cmidrule(lr){7-9}\cmidrule(lr){10-12}
\(N\) & network & diam. & \(\SPT\) & common & saving & \(\SPT\) & common & saving & \(\SPT\) & common & saving\\
\midrule
16 & small world & 4 & 165 & 210\,T & 21.4 & 360 & 420\,T & 14.3 & 330 & 390\,T & 15.4\\
16 & grid & 6 & 210 & 300\,T & 30.0 & 405 & 435\,T & 6.9 & 375 & 405\,T & 7.4\\
25 & small world & 5 & 312 & 432\,T & 27.8 & 768 & 744\,T & \(-3.2\) & 696 & 720\,T & 3.3\\
25 & grid & 8 & 432 & 576\,T & 25.0 & 840 & 768\,T & \(-9.4\) & 768 & 840\,G & 8.6\\
36 & small world & 7 & 525 & 595\,T & 11.8 & 1155 & 1225\,T & 5.7 & 1120 & 1190\,T & 5.9\\
36 & grid & 10 & 735 & 980\,T & 25.0 & 1295 & 1260\,T & \(-2.8\) & 1190 & 1320\,G & 9.8\\
\bottomrule
\end{tabular}
\tabnote{Communication cost of \(\SPT\) and of the cheapest common design (T: ranked common tree, G: full physical graph) at \(\epsilon=10^{-2}\) with penalties optimized for every edge and coordinate.}
\end{table*}

\end{document}